\documentclass[Afour,sageh,times]{sagej}

\usepackage{amsmath,amssymb,mathrsfs,amsfonts,bm}
\usepackage[ruled,vlined]{algorithm2e}
\usepackage{array} 
\usepackage{graphicx}
\usepackage{subcaption}
\usepackage{color}
\usepackage{multirow}
\usepackage{siunitx}
\usepackage{rotating}
\usepackage{placeins} 
\usepackage{tikz}
\usetikzlibrary{arrows.meta, positioning, shapes.geometric, fit}

\newcommand{\Ad}{\mathrm{Ad}}
\newcommand{\ad}{\mathrm{ad}}

\newcommand{\M}{M}
\newcommand{\K}{K}
\newcommand{\D}{D}
\newcommand{\F}{F}
\newcommand{\cross}{^\wedge}
\newcommand{\ve}{^\vee}

\newcommand{\diag}{\mathrm{diag}}

\renewcommand{\L}{1}

\begin{document}


\title{A Unified Dissipative Observer Framework for Dynamic State Estimation of Soft Continuum Robots}

\author{Tongjia Zheng and Jessica Burgner-Kahrs}

\affiliation{The authors are with the Continuum Robotics Laboratory and the Robotics Institute at the University of Toronto, ON, Canada. 
}

\corrauth{Tongjia Zheng}

\email{tongjia.zheng@utoronto.ca}

\begin{abstract}
Soft continuum robots have infinite-dimensional states, but sensing is discrete, heterogeneous, and spatially sparse. Existing dynamic estimators often restrict measurement types and locations. We present a dissipative observer framework derived directly from full Cosserat rod dynamics. A common energy-dissipation construction accepts any available combination of pose, linear and angular velocity, strain, strain rate, force, and moment measurements at boundaries, interior points, or over distributed intervals without observer redesign. This flexibility enables systematic gain-tuning and measurement-placement studies. Wrench corrections support derivative (D) and proportional--derivative (PD) modes. We simplify PD tuning through gain scaling based on a spring--mass analogy. Numerical sweeps show that convergence time first decreases then increases with D gain across all tested correction families and locations, yielding well-defined optima. This convexity also holds for PD modes at fixed P gain. Optimal scaled D gain varies approximately linearly with P gain. Fitting this empirical relation reduces two-dimensional PD tuning to P-gain selection. Spatial sweeps of D modes show that velocity measurements favor the tip, while wrench and strain rate measurements favor the base. Toward opposite ends, external corrections require rapidly increasing gains to maintain convergence speed, risking numerical instability. Internal corrections lose convergence speed with little benefit from gain adjustment. Experiments evaluate 29 correction combinations on a tendon-driven robot under approximate calibration. Proportional correction improves accuracy under model uncertainty. Well-placed pose measurements provide the main accuracy benefit, complemented by strain sensing. All 29 combinations run 2.56--4.53 times faster than real time on average.
\end{abstract}

\keywords{Soft robots, continuum robots, state estimation, Cosserat rod theory}

\maketitle

\section{Introduction}

Soft continuum robots can navigate confined spaces, with applications in minimally invasive surgery, inspection and repair, and search and rescue~\citep{burgner2015continuum, russo2023ContinuumRobotsOverview, hawkes2017SoftRobotThat}. These tasks require estimates of deformation and motion along the robot's length. Yet the body can deform anywhere, making complete measurement impractical. One approach is high-fidelity forward simulation, which predicts this distributed state from a mechanical model, actuation inputs, and initial conditions~\citep{faure2012SOFAMultiModelFramework, till2019real, mathew2022sorosim}. Such prediction is open-loop. Errors in the parameters, inputs, or initial conditions can cause the predicted trajectory to drift from the real robot. Simulation alone offers no mechanism to correct this error. State estimation closes the loop by combining model prediction with sparse measurements to recover unmeasured states.

What can be recovered depends on the model. Model complexity affects both the detail of the reconstructed state and the difficulty of estimation. At one extreme, a fixed-length planar constant-curvature arc has a single curvature recoverable from tip position or orientation~\citep{webster2010design}, but can lose accuracy under loading and dynamic motion~\citep{mehl2024AdaptiveStateEstimation, pei2025PolynomialCurvatureModel, zhang2026StochasticAdaptiveEstimation}. At the other extreme, Cosserat rod dynamics retains infinite-dimensional pose, velocity, and strain fields, with internal wrench related through the constitutive law~\citep{simo1988dynamics, renda2014dynamic}, but also makes reconstruction from sparse measurements and estimator design more challenging.

\begin{table*}
\small
\setlength{\tabcolsep}{0.35em}
\renewcommand{\arraystretch}{1.45}
    \centering
    \caption{Overview of related work on continuum robot state estimation. ``Measurements'' lists quantities the estimator obtains from sensors, and ``Actuation inputs'' lists actuation quantities that must be commanded or otherwise known. Model parameters such as segment lengths, mass, and stiffness are assumed known throughout and are not listed.}
    \label{tab:survey}
    \newcolumntype{L}[1]{>{\raggedright\arraybackslash}p{#1}}
    \begin{tabular}{L{7.5em}L{12em}L{11.5em}L{7em}L{12em}}
        \hline
        Reference & Model & Measurements & Actuation inputs & Estimation Method \\
        \hline
        \multicolumn{5}{c}{\textbf{Static/quasi-static}} \\
        \hline
        \citep{song2015electromagnetic} & Cubic Bézier curve & Position and tangent direction (5-DoF) at section tips & --- & Bézier interpolation + least-squares fit \\
        \citep{bezawada2022ShapeReconstructionSoft} & Pythagorean hodograph curves & Position (vision), IMU orientation at multiple points & --- & Energy-minimizing constrained optimization \\
        \citep{anderson2017continuum} & Cosserat rod statics & Position at multiple points & --- & Arclength Kalman--Bucy filter + smoother \\
        \citep{venkiteswaran2019ShapeContactForceb} & Pseudo-rigid-body statics & stereo-vision shape & Actuation wrench & Nonlinear static equilibrium solver \\
        \citep{sadati2020stiffness} & Cosserat rod statics & Base wrench & Chamber pressure & Forward ODE integration \\
        \citep{lilge2022continuum} & Simplified quasi-static Cosserat rod & Pose, strain at one or more points & --- & Gaussian process regression \\
        \citep{stella2024SoftRobotShape} & Drift-augmented PCC kinematics & Orientations at section boundaries & --- & Jacobian-pseudoinverse iteration \\
        \citep{ferguson2024unified} & Cosserat rod statics with distributed load states & Position, strain at multiple points & --- & Gaussian process regression \\
        \citep{feliu2025actuation} & Reduced-order Cosserat rod statics & Tendon tension \& displacement & --- & Constrained nonlinear optimization \\
        \citep{pei2025PolynomialCurvatureModel} & Polynomial curvature kinematics & IMU orientations at multiple points & Tendon lengths & Nonlinear least squares on $SO(3)$ \\
        \citep{liu2025ModelBased3DShape} & Finite-element statics & Sparse distributed surface strain & Pneumatic pressure & Constrained nonlinear optimization \\
        \hline
        \multicolumn{5}{c}{\textbf{Dynamic}} \\
        \hline
        \citep{loo2019h} & Constant-curvature dynamics & Tip position & Chamber pressure & $H_\infty$-based extended Kalman filter \\
        \citep{rucker2022task} & Discrete planar Kirchhoff rod dynamics & Tip position \& velocity & Actuator torques & Passive force-injection observer \\
        \citep{mehl2024AdaptiveStateEstimation} & Constant-curvature dynamics & Base wrench & Chamber pressure & Joint UKF with online stiffness estimation \\
        \citep{feliu2024dynamic} & Reduced-order Cosserat rod dynamics & Tendon length change & Tendon tension & SDRE nonlinear observer \\
        \citep{zhengRoboSoft2024estimating} & Cosserat rod dynamics & Tip pose \& velocity & Tendon tension & PDE-based boundary observer \\
        \citep{zhengTAC2025full} & Cosserat rod dynamics & Tip velocity & Tendon tension & PDE-based boundary observer \\
        \citep{teetaert2025StochasticFrameworkContinuousTime} & Stochastic Cosserat rod kinematics & Pose, angular velocity, strain at one or more points & --- & Factor-graph batch optimization \\
        \citep{zhengIJRR2026estimating} & Cosserat rod dynamics & Base internal wrench and/or tip pose \& velocity & Tendon tension & PDE-based boundary observer (base/tip dual) \\
        \citep{zhang2026StochasticAdaptiveEstimation} & Multimodel polynomial curvature kinematics & Position, orientation, or pose at one or more points & Tip bending angle change & Interacting multiple-model EKF \\
        \citep{ferguson2026BayesianContinuumRobot} & Discretized Cosserat rod dynamics & Position; FBG bending strain & Tendon tensions (Gaussian priors) & Factor graph + batch fixed-lag smoothing \\
        This work & Cosserat rod dynamics & Any combination of state measurements at arbitrary points & Tendon tension & Dissipative observer framework \\
        \hline
    \end{tabular}
\end{table*}

These modeling choices shape the existing methods surveyed in Table~\ref{tab:survey}, which summarizes their models, measurements, and algorithms. Models may be geometric~\citep{pei2025PolynomialCurvatureModel} or mechanical~\citep{rucker2022task}, static~\citep{anderson2017continuum} or dynamic~\citep{feliu2024dynamic}, and deterministic~\citep{zhengIJRR2026estimating} or stochastic~\citep{teetaert2025StochasticFrameworkContinuousTime}. Purely geometric models omit force and inertial effects~\citep{bezawada2022ShapeReconstructionSoft, pei2025PolynomialCurvatureModel}. Repeated static estimation can track a moving shape, but performance can degrade during dynamic motion~\citep{feliu2025actuation, pei2025PolynomialCurvatureModel, teetaert2025StochasticFrameworkContinuousTime}. These limitations have motivated the recent trend towards mechanics-based dynamic models that explicitly describe temporal evolution~\citep{rucker2022task, mehl2024AdaptiveStateEstimation, feliu2024dynamic, ferguson2026BayesianContinuumRobot}. Measurements are also diverse, including pose, velocity, wrench, tendon displacement, and distributed strain. Algorithms range from curve fitting and constrained optimization to observers and filters. Together, the model and the supported measurements determine what an estimator can recover and which sensors it needs.

This connection between estimator design and sensing limits how readily a method can be used on another robot. Most existing estimators are formulated for specific sensing configurations. However, different robots have different sensing modalities and locations. Their sensors measure different physical quantities at selected points or over limited regions of the body. Using a new measurement type or location can therefore require reformulating the estimator. The gap is a common state-estimation construction that incorporates these heterogeneous, spatially sparse measurements while retaining the distributed mechanical dynamics. Such a construction should accept sufficiently informative combinations of available measurements without requiring a particular modality or a separate design for each sensing configuration.

To address this gap, we present a unified dissipative observer framework based on the full Cosserat rod dynamics. It predicts the distributed mechanical state and applies corrections based on available measurements. These may include pose, velocity, strain, strain rate, force, and moment at boundaries, interior points, or over intervals. To incorporate these measurements consistently, we construct the corrections using a common energy-dissipation principle. Power-conjugate pairs, such as wrench and velocity or internal wrench and strain rate, guide how corrections based on each measurement type enter the observer. The corresponding power contributions are additive, so modalities can be combined or omitted without redesigning the observer. The formulation retains the infinite-dimensional state and remains governed by Cosserat rod dynamics. It can therefore use existing rod simulation algorithms. This common construction also allows us to compare sensing configurations and study measurement placement and observer gain selection. With an accurate model, we assess how measurement type, location, and gains affect convergence. Under model uncertainty, we examine their effects on estimation accuracy.

\textbf{Contributions.} This work makes three contributions.
\begin{itemize}
    \item \textit{A unified observer framework.} We develop an observer based on the full Cosserat rod dynamics. A common energy-dissipation construction combines pose, velocity, strain, strain-rate, force, and moment measurements without observer redesign. The framework supports derivative (D) corrections and proportional--derivative (PD) wrench corrections.
    \item \textit{Measurement-placement guidance.} We identify informative measurement locations for each correction family through spatial sweeps. The results show when gain adjustment can compensate for poor placement and when the required gains risk numerical instability.
    \item \textit{Simplified PD gain tuning.} We introduce spring--mass-inspired gain scaling to simplify PD tuning. Numerical sweeps characterize gain convexity and show an approximately linear relation between the optimal D gain and the P gain. Once fitted, this empirical relation sets the D gain from the chosen P gain.
\end{itemize}
We evaluate the framework using 29 correction combinations on a tendon-driven robot. The experiments show the benefits of direct pose sensing and demonstrate faster-than-real-time execution.

\textbf{Relation to prior work.} Our framework builds on boundary observers that establish the energy-dissipation principle for base and tip corrections~\citep{zhengRoboSoft2024estimating, zhengTAC2025full, zhengIJRR2026estimating}. The present work extends this construction to interior and distributed corrections and adds strain and strain-rate measurements. Other dynamic estimators use reduced-order models~\citep{loo2019h, mehl2024AdaptiveStateEstimation, feliu2024dynamic} or finite-dimensional discretization~\citep{rucker2022task}. Our formulation instead works directly with the Cosserat rod PDEs and retains the infinite-dimensional state. The closest work is the recent preprint~\citep{ferguson2026BayesianContinuumRobot}, which combines heterogeneous measurements with Cosserat rod dynamics through Bayesian batch optimization over a sliding time window. It formulates position and bending-strain measurement factors and also estimates uncertain external loads. Our deterministic observer instead uses a common dissipative correction construction that accommodates a broad range of state measurements, including internal wrench. We further investigate how measurement type, location, and spatial coverage affect estimation performance and gain selection.

These comparisons focus on model descriptiveness and supported measurements. Existing methods also offer complementary capabilities. Some quantify model and measurement uncertainty~\citep{lilge2022continuum, ferguson2024unified, mehl2024AdaptiveStateEstimation, teetaert2025StochasticFrameworkContinuousTime, zhang2026StochasticAdaptiveEstimation, ferguson2026BayesianContinuumRobot} or provide robustness bounds~\citep{loo2019h}. Others estimate external forces~\citep{ferguson2024unified, anderson2017continuum, venkiteswaran2019ShapeContactForceb, sadati2020stiffness, feliu2025actuation, ferguson2026BayesianContinuumRobot} or identify unknown model parameters~\citep{anderson2017continuum, ferguson2024unified, mehl2024AdaptiveStateEstimation}. Our observer is deterministic and does not assign a probability distribution or covariance to the estimated state. We also treat external forces as prescribed inputs and use fixed model parameters. These complementary capabilities remain outside the present scope. Adapting the cited approaches could allow them to be studied within the proposed framework.

\section{Formulation of the State Estimation Problem}
\label{sec:modeling}

We model the robot using dynamic Cosserat rod theory~\citep{rucker2011statics,renda2014dynamic} and Lie group notation~\citep{murray2017mathematical}. Table~\ref{tab:nomenclature} lists the symbols; Appendix~\ref{sec:modeling_details} provides the Lie group definitions.

\subsection{Cosserat Rod Model}

\begin{figure}[t]
    \centering
    \includegraphics[width=0.9\columnwidth]{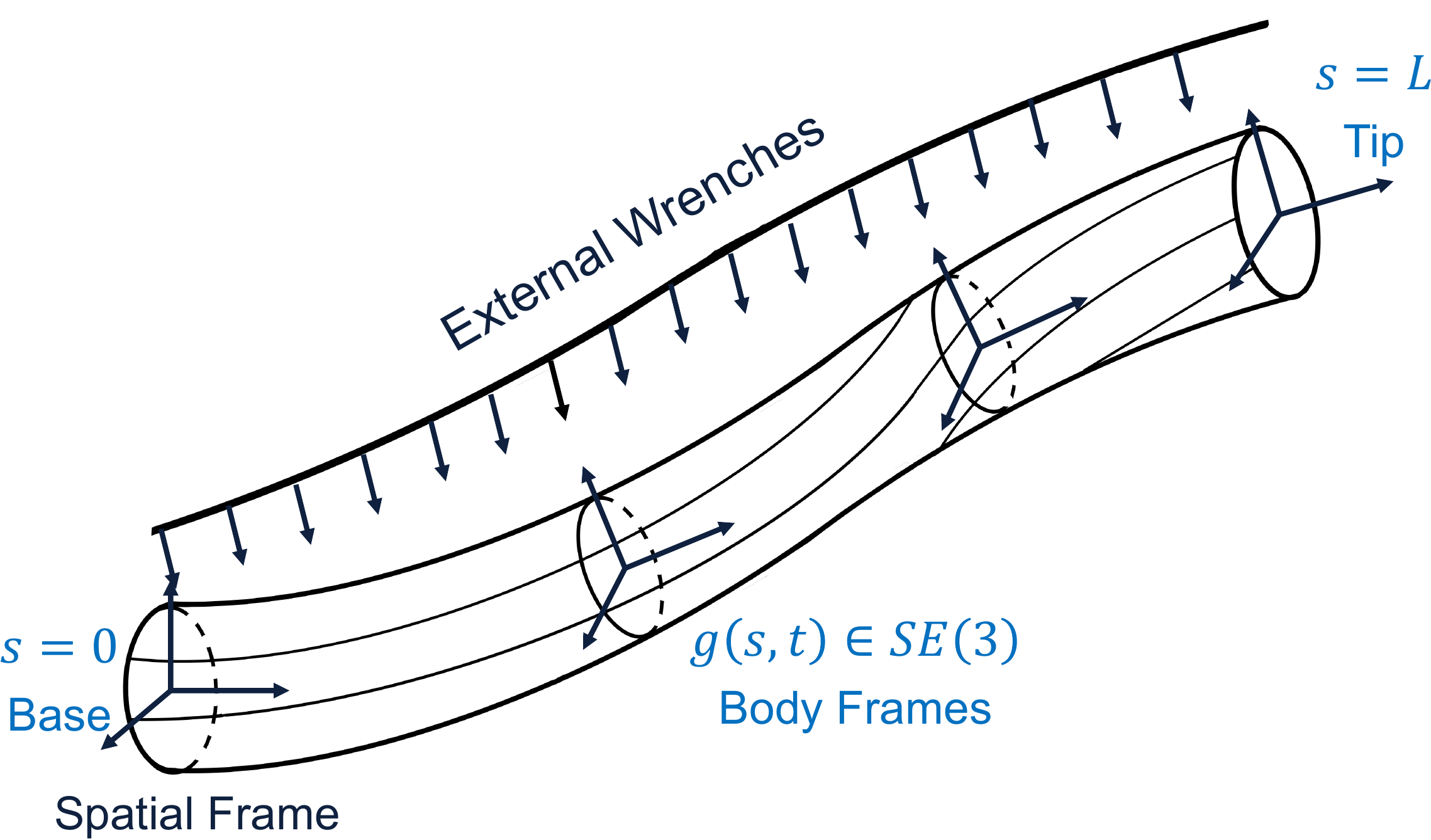}
    \caption{In Cosserat rod theory the robot is represented as a one-parameter family of rigid cross-sections distributed along a centerline.}
\label{fig:Cosserat_rod}
\end{figure}

\begin{table}[]
  \small
  \setlength{\tabcolsep}{2pt}
  \renewcommand{\arraystretch}{1.2}
  \centering
  \caption{Nomenclature in the Cosserat rod model}
  \label{tab:nomenclature}
  \begin{tabular}{rl}
    \hline
    $s\in[0,\L]$ & arc parameter \\
    $t\in\mathbb{R}$ & time \\
    $(\cdot)',~\dot{(\cdot)}$ & spatial and time derivatives \\
    $p(s,t)\in\mathbb{R}^3$ & position \\
    $R(s,t)\in SO(3)$ & orientation \\
    $g = (R,p)\in SE(3)$ & pose \\
    $v(s,t)\in\mathbb{R}^3$ & linear velocity \\
    $w(s,t)\in\mathbb{R}^3$ & angular velocity \\
    $\eta = [w^\top~v^\top]^\top$ & velocity twist \\
    $q(s,t),q_o(s)\in\mathbb{R}^3$ & linear strain, reference linear strain \\
    $u(s,t),u_o(s)\in\mathbb{R}^3$ & angular strain, reference angular strain \\
    $\xi = [u^\top~q^\top]^\top$ & strain twist \\
    $\xi_o = [u_o^\top~q_o^\top]^\top$ & reference strain twist \\
    $n(s,t)\in\mathbb{R}^3$ & internal force \\
    $m(s,t)\in\mathbb{R}^3$ & internal moment \\
    $\Lambda = [m^\top~n^\top]^\top$ & total internal wrench \\
    $\Lambda_{\text{elast}}(s,t)$ & elastic wrench \\
    $\Lambda_{\text{act}}(s,t)$ & applied internal wrench by actuators \\
    $f(s,t)\in\mathbb{R}^3$ & external force \\
    $l(s,t)\in\mathbb{R}^3$ & external moment \\
    $\F = [l^\top~f^\top]^\top$ & external wrench \\
    $g_0(t)$, $\eta_0(t)$ & applied base pose and velocity \\
    $\F_{\L}(t)$ & applied tip wrench \\
    $\bar{\Lambda}_0(t)$ & base wrench measurement \\
    $\bar{g}_{\L}(t)$, $\bar{\eta}_{\L}(t)$ & tip pose and velocity measurement \\
    $\Gamma_{(\cdot)}$ & observer gains \\
    $\M_l(s)\in\mathbb{R}^{3\times3}$ & linear inertia matrix \\
    $\M_a(s)\in\mathbb{R}^{3\times3}$ & angular inertia matrix \\
    $\M=\diag(\M_a,\M_l)$ & inertia matrix \\
    $K_l(s)\in\mathbb{R}^{3\times3}$ & linear stiffness matrix \\
    $K_a(s)\in\mathbb{R}^{3\times3}$ & angular stiffness matrix \\
    $\K=\diag(\K_a,\K_l)$ & stiffness matrix \\
    \hline
  \end{tabular}
\end{table}

At normalized arclength $s\in[0,\L]$ and time $t$, each cross-section has pose $g(s,t)=(R,p)\in SE(3)$, with orientation $R$ and position $p$ (Fig.~\ref{fig:Cosserat_rod}). The body-frame twists $\eta=[w^\top~v^\top]^\top$ and $\xi=[u^\top~q^\top]^\top$ collect angular and linear velocity and strain, respectively. Internal and external wrenches are $\Lambda=[m^\top~n^\top]^\top$ and $\F=[l^\top~f^\top]^\top$, with moment components first. Primes and dots denote spatial and time derivatives. The kinematics are
\begin{align}
  \dot{g} & =g\eta^\wedge, \label{eq:kinematics} \\
  g' & =g\xi^\wedge, \label{eq:forward_kinematics} \\
  \dot{\xi} & =\eta'+\ad_{\xi}\eta. \label{eq:compatibility}
\end{align}
where the last one is the compatibility equation. The momentum balance is
\begin{align} \label{eq:dynamics}
  \M\dot{\eta}-\ad_\eta^\top\M\eta=\Lambda'-\ad_\xi^\top\Lambda+\F.
\end{align}
Here, $\Lambda$ is the total internal wrench, comprising the elastic wrench $\Lambda_{\text{elast}}$ and any internal actuation wrench. The elastic wrench depends on strain through the Kelvin--Voigt constitutive law:
\begin{align} \label{eq:linear_constitutive_law}
  \Lambda_{\text{elast}} = \K(\xi-\xi_o) + \D\dot{\xi}.
\end{align}
$\M(s)$, $\K(s)$, and $\D(s)$ are cross-sectional inertia, stiffness, and damping matrices, and $\xi_o(s)$ is the reference strain. These fields may vary along the rod. Gravity contributes $\diag(R^\top,R^\top)\F_G(s)$ to $\F$, where $\F_G$ is expressed in the global frame. The boundary conditions are
\begin{align}
  g(0,t)=g_0(t), \quad \eta(0,t)=\eta_0(t), \quad \Lambda(\L,t)=\F_{\L}(t),
\end{align}
with prescribed base pose $g_0$, base velocity $\eta_0$ (zero for a fixed base), and tip wrench $\F_{\L}$ (zero for an unloaded tip).

\subsection{Kirchhoff Rod}

When shear and elongation are negligible, fixing $q\equiv q_o$ gives a Kirchhoff rod. The angular strain $u$ carries the remaining bending and torsion DOFs; internal force $n$ enforces the linear-strain constraint rather than following a constitutive law. In this case, angular motion determines linear motion, and the converse holds for planar motion~\citep{zhengIJRR2026estimating}. This redundancy affects measurement requirements and gain tuning. The component equations are given in Appendix~\ref{sec:kirchhoff_details}.

\subsection{The State Estimation Problem}

The objective is to estimate the infinite-dimensional pose $g(s,t)$, strain $\xi(s,t)$, velocity $\eta(s,t)$, and internal-wrench $\Lambda(s,t)$ fields throughout the robot as they evolve in time, including the states that are not directly measured. We distinguish the following information.

\textit{Model.} The nominal inertia and stiffness fields $\M$ and $\K$ are known but may be inaccurate. Their nominal values can be obtained from the robot's geometry and material properties. The damping field $\D$ need not be known.

\textit{Inputs.} The boundary conditions $g_0(t)$, $\eta_0(t)$, and $\F_{\L}(t)$ are known. Actuation inputs and the model relating them to internal or external wrench contributions are also assumed known. These inputs may be prescribed or measured. For example, base motion can be obtained from tracking, and the applied tip wrench can be measured with a force/torque sensor. Inputs drive the model prediction. The state measurements below are used to correct that prediction.

\textit{Measurements.} For a continuum robot, there are several common types of measurements:
\begin{itemize}
    \item Point pose and velocity: $\bar{g}_{s_a}(t)$ and $\bar{\eta}_{s_a}(t)$, $s_a \in S_1$, where $S_1$ is the set of measurement locations. Pose can be obtained from motion tracking or onboard localization, with velocity derived from pose trajectories. IMUs can provide orientation measurements.
    \item Point internal wrench: $\bar{\Lambda}_{s_b}(t)$, $s_b\in S_2$, where $S_2$ is the set of measurement locations. These measurements can be obtained using embedded force/torque sensors.
    \item Distributed pose and velocity: $\bar{g}(s,t)$ and $\bar{\eta}(s,t)$, $s\in I_{\text{ext}}$, where $I_{\text{ext}}\subset[0,\L]$ comprises one or more intervals. These measurements describe fields over spatial regions. Imaging can provide dense spatial observations from which a pose field is reconstructed. Curve fitting can also supply such a field from spatial samples. The velocity field can then be derived from its evolution in time.
    \item Distributed strain and strain rate: $\bar{\xi}(s,t)$ and $\dot{\bar{\xi}}(s,t)$, $s\in I_{\text{int}}$, where $I_{\text{int}}\subset[0,\L]$ comprises one or more intervals. Strain can be obtained using embedded sensors, such as fiber Bragg grating (FBG) sensors, with strain rate derived from strain measurements over time.
\end{itemize}

In practice, only a subset of the above measurements is available. Different sensing configurations provide different combinations of these quantities and locations. We aim to design a state estimation algorithm that combines the model, known inputs, and whichever measurements are available in a unified way.

\subsection{Tendon Actuation}

We use tendon-driven robots as an example of how to model the actuation inputs. The estimation framework also applies to other robot designs when their actuation is properly modeled, for example through internal or external wrench contributions. Fluidic actuators can be approximated in a similar way~\citep{till2019real,renda2020geometric}.

We represent tendon actuation by a distributed internal wrench:
\begin{align} \label{eq:total_internal_wrench}
  \Lambda(s,t) & =\Lambda_{\text{elast}}(s,t)+\Lambda_{\text{act}}(s,t),
\end{align}
where
\begin{align}\label{eq:actuator_model}
  \Lambda_{\text{act}}(s,t)=\sum_{i=1}^2\frac{\tau_i(s,t)}{\|T_i(s)\|}
  \begin{bmatrix}
    d_i(s)\cross T_i(s) \\
    T_i(s)
  \end{bmatrix}
\end{align}
Here $d_i(s)$ is the tendon offset in the body frame, $T_i=q+u\cross d_i+d_i'$ is the tendon tangent, and $\tau_i(s,t)$ is the local tension. The known inputs are the actuator-side tensions $\tau_{i,0}(t)$ before the first guide disk, which can be measured by load cells at the robot's base. Friction at tendon--disk contacts can cause tension loss along the rod, so the local tension may differ from the measured actuator-side value. The spatial distribution $\tau_i(s,t)$ is computed from these inputs using the tendon routing and friction model in Appendix~\ref{sec:tendon_friction_details}.

\section{Dissipative Cosserat Rod Observers}

\subsection{Energy Dissipation of Cosserat Rods}

Our observer algorithm is inspired by the principle of energy dissipation. In a mechanical system, dissipative inputs reduce the total energy over time. Dissipation can appear in various forms, each corresponding to a mechanism for injecting measurement-based corrections. To illustrate these mechanisms, consider a Cosserat rod with mobile-base velocity $\check{\eta}_0(t)$, tip wrench $\check{\F}_{\L}(t)$, distributed external wrench $\check{\F}(s,t)$, and distributed internal wrench $\check{\Lambda}(s,t)$. Checked quantities denote inputs added to modify the rod's energy:
\begin{align} \label{eq:full_governing_equations}
\begin{split}
\dot{\xi} & =\eta'+\ad_{\xi}\eta, \\
\M\dot{\eta}-\ad_\eta^\top\M\eta & =\Lambda'-\ad_\xi^\top\Lambda+\check{\F},
\end{split}
\end{align}
where $\Lambda=\K(\xi-\xi_o)+\check{\Lambda}$, with boundary conditions
\begin{align*}
\eta(0,t) & =\check{\eta}_0(t), \\
\Lambda(\L,t) & =\check{\F}_{\L}(t).
\end{align*}

The total energy of the rod is given by:
\begin{align}
E(t)=\frac{1}{2}\int_0^{\L}\big[(\xi-\xi_o)^\top\K(\xi-\xi_o)+\eta^\top\M\eta\big] \,ds,
\end{align}
Differentiating this energy and substituting the constitutive law and governing equations gives
\begin{align}\label{eq:E_dot}
\begin{split}
\dot{E} & = \int_0^{\L} ( \xi - \xi_o )^\top\K\dot{\xi} + \eta^\top\M\dot{\eta} \,ds \\
& = \int_0^{\L} ( \Lambda - \check{\Lambda} )^\top\dot{\xi} + \eta^\top\M\dot{\eta} \,ds \\
& = \int_0^{\L} - \check{\Lambda}^\top\dot{\xi} + \Lambda^\top(\eta'+\ad_\xi\eta) \\
& \quad + \eta^\top ( \Lambda' - \ad_\xi^\top\Lambda + \ad_\eta^\top\M\eta + \check{\F} ) \,ds.
\end{split}
\end{align}
Integration by parts separates the power transferred at the boundaries from the power supplied by distributed inputs. Applying it to $\Lambda^\top\eta'$ gives
\begin{align}\label{eq:E_dot_clean_form}
\begin{split}
\dot{E} & = \Lambda^\top\eta\mid_0^{\L} + \int_0^{\L} \Big[ - \check{\Lambda}^\top\dot{\xi} - \Lambda'^\top\eta + \Lambda^\top\ad_\xi\eta + \eta^\top\Lambda' \\
& \quad - (\ad_\xi\eta)^\top\Lambda + (\ad_\eta\eta)^\top\M\eta + \check{\F}^\top\eta \Big] \,ds \\
& = \check{\F}_{\L}^\top(t)\eta(\L,t) - \Lambda^\top(0,t)\check{\eta}_0(t) \\
& \quad + \int_0^{\L} - \check{\Lambda}^\top\dot{\xi} + \check{\F}^\top\eta \,ds.
\end{split}
\end{align}
Each term in the final expression represents power. The boundary terms pair wrench with velocity, while the distributed terms pair external wrench with velocity and internal wrench with strain rate. If all checked inputs are zero, the rod is conservative: $\dot{E}=0$, and its total energy is constant. The key idea is to choose these inputs so that their power contributions become negative quadratic forms in the corresponding variables. They then act as dissipative mechanisms that remove energy from the rod. Because the contributions are additive, each can be designed separately and then combined with the others. In the following subsections, we examine one injection at a time, setting all other checked inputs to zero.

\subsection{Boundary Point Dissipation}

Boundary point dissipation is obtained by setting the tip wrench to $\check{\F}_{\L}(t)=-\Gamma_1\eta(\L,t)$, where $\Gamma_1\in\mathbb{R}^{6\times6}$ is positive definite\footnote{Throughout this work, $\Gamma$ with a subscript denotes a positive definite gain matrix associated with the corresponding injection location or mode.}:
\begin{align*}
\dot{E} & = - \eta^\top(\L,t)\Gamma_1\eta(\L,t)<0.
\end{align*}
This is equivalent to a tip damper. At the base, setting $\check{\eta}_0(t)=\Gamma_0\Lambda(0,t)$ with positive-definite $\Gamma_0$ gives
\begin{align*}
\dot{E} & = -\Lambda^\top(0,t)\Gamma_0\Lambda(0,t)<0.
\end{align*}
This base motion also dissipates energy. We call such negative-definite contributions to $\dot{E}$ \textit{dissipative terms}. Boundary dissipation was used in \citep{zhengRoboSoft2024estimating, zhengTAC2025full, zhengIJRR2026estimating}, whereas the following mechanisms are new in this work.

\subsubsection{Interior Point Dissipation}

We notice that the same power-balance argument extends beyond the boundaries. Point dissipation can be applied at any interior location $s_a\in(0,\L)$. An injected external wrench $\check{\F}_{s_a}(t)$ produces the internal-wrench jump
\begin{align}\label{eq:wrench_consistency}
\Lambda(s_a^+,t) = \Lambda(s_a^-,t) - \check{\F}_{s_a}(t).
\end{align}
To determine its contribution to the energy balance, set the boundary inputs to zero in \eqref{eq:E_dot}:
\begin{align}
\begin{split}
\dot{E} &= \int_0^{\L} \Lambda^\top(\eta'+\ad_\xi\eta) \\
& \quad + \eta^\top ( \Lambda' - \ad_\xi^\top\Lambda + \ad_\eta^\top\M\eta ) \,ds.
\end{split}
\end{align}
Because the injection makes $\Lambda$ discontinuous at $s_a$, the $\Lambda^\top\eta'$ term must be integrated over the two segments:
\begin{align*}
\int_0^{\L} \Lambda^\top\eta'\,ds
&=
\int_0^{s_a} \Lambda^\top\eta'\,ds
+
\int_{s_a}^{\L} \Lambda^\top\eta'\,ds \\
&=
\Lambda^\top\eta\mid_0^{s_a^-}
+
\Lambda^\top\eta\mid_{s_a^+}^{\L} \\
& \quad -
\int_0^{s_a} \Lambda'^\top\eta\,ds
-
\int_{s_a}^{\L} \Lambda'^\top\eta\,ds.
\end{align*}
Consequently,
\begin{align*}
\dot{E}
&=
\Lambda^\top\eta\mid_0^{s_a^-}
+
\Lambda^\top\eta\mid_{s_a^+}^{\L} +
\int_0^{\L} \Big[
-\Lambda'^\top\eta
+ \Lambda^\top\ad_\xi\eta \\
& \quad + \eta^\top\Lambda'
- (\ad_\xi\eta)^\top\Lambda
+ (\ad_\eta\eta)^\top\M\eta
\Big]\,ds.
\end{align*}
After cancellation,
\begin{align*}
\dot{E} &=
\Lambda^\top(\L,t)\eta(\L,t)
- \Lambda^\top(0,t)\eta(0,t) \\
& \quad +
\big(\Lambda(s_a^-,t)-\Lambda(s_a^+,t)\big)^\top\eta(s_a,t).
\end{align*}
The jump condition then converts the remaining interior boundary term into injected power:
\begin{align*}
\dot{E} & = \check{\F}_{s_a}^\top(t)\eta(s_a,t).
\end{align*}
Choosing $\check{\F}_{s_a}(t)=-\Gamma_a\eta(s_a,t)$ gives
\begin{align*}
\dot{E} & = - \eta^\top(s_a,t)\Gamma_a\eta(s_a,t)<0.
\end{align*}

The dual construction uses a velocity injection $\check{\eta}_{s_b}(t)$ at $s_b\in(0,\L)$ that satisfies
\begin{align*}
\eta(s_b^+,t) = \eta(s_b^-,t) + \check{\eta}_{s_b}(t).
\end{align*}
This represents two rod segments with relative velocity $\check{\eta}_{s_b}(t)$, giving
\begin{align*}
\dot{E} & = - \Lambda^\top(s_b,t)\check{\eta}_{s_b}(t).
\end{align*}
Setting $\check{\eta}_{s_b}(t)=\Gamma_b\Lambda(s_b,t)$ gives
\begin{align*}
\dot{E}  = - \Lambda^\top(s_b,t)\Gamma_b\Lambda(s_b,t)<0.
\end{align*}

Because these contributions are additive, injections can be placed at multiple locations:
\begin{align*}
\dot{E} & = \sum_{s_a\in S_1}\check{\F}_{s_a}^\top(t)\eta(s_a,t) - \sum_{s_b\in S_2}\Lambda^\top(s_b,t)\check{\eta}_{s_b}(t), \\
& = - \sum_{s_a\in S_1} \eta^\top(s_a,t)\Gamma_a\eta(s_a,t) \\
& \quad - \sum_{s_b\in S_2}\Lambda^\top(s_b,t)\Gamma_b\Lambda(s_b,t),
\end{align*}
where $S_1$ and $S_2$ are discrete location sets. This motivates the multi-location observer developed later.

\subsubsection{Distributed External Dissipation}

The same construction also extends from isolated points to spatial regions. For distributed external dissipation, set $\check{\F}=-\Gamma_{\text{ext}}\eta$ on a nonzero-measure set $I_{\text{ext}}\subset[0,\L]$, consisting of one or more intervals. With all other inputs zero,
\begin{align}
\begin{split}
\dot{E} & = \int_0^{\L} \check{\F}^\top\eta \,ds \\
& = \int_{I_{\text{ext}}} -\eta^\top\Gamma_{\text{ext}}\eta \,ds.
\end{split}
\end{align}
This represents distributed external damping, such as aerodynamic drag, and shows that the point construction has a direct distributed analogue.

\subsubsection{Distributed Internal Dissipation}

Another analogous construction acts through the constitutive law. For distributed internal dissipation, set $\check{\Lambda}=\Gamma_{\text{int}}\dot{\xi}$ on a nonzero-measure set $I_{\text{int}}\subset[0,\L]$. With all other inputs zero,
\begin{align}
\begin{split}
\dot{E} & = \int_0^{\L} -\check{\Lambda}^\top\dot{\xi} \,ds \\
& = \int_{I_{\text{int}}} -\dot{\xi}^\top\Gamma_{\text{int}}\dot{\xi} \,ds.
\end{split}
\end{align}
This represents distributed internal damping, such as material damping. Together, the external and internal cases cover the two ways in which distributed measurements enter the rod dynamics.

Since all four mechanisms are additive, they can be combined to incorporate any available measurements. We use this property to construct the unified observer in the next section.

\subsection{Observer Design}
\label{section:observer_design}

We now assemble the dissipative mechanisms above into a unified observer that accommodates all the measurement types introduced earlier. Following the model-prediction paradigm, we formulate the observer as a Cosserat rod model augmented with corrections driven by the discrepancies between its estimates and the measurements.

The observer evolves according to
\begin{align}
\dot{\xi} & = \eta' + \ad_{\xi}\eta, \label{eq:general_observer_1} \\
\M\dot{\eta} - \ad_\eta^\top\M\eta & = \Lambda' - \ad_\xi^\top\Lambda + \F, \label{eq:general_observer_2}
\end{align}
with reconstruction equation
\begin{align}\label{eq:construct_g_from_xi}
g' & = g\xi^\wedge,
\end{align}
boundary conditions
\begin{align}
g(0,t) & =g_0(t), \label{eq:observer_base_pose_bc}\\
\eta(0,t) & =\eta_0(t) + \check{\eta}_0(t), \label{eq:observer_base_velocity_bc}\\
\Lambda(\L,t) & =\F_{\L}(t) + \check{\F}_{\L}(t), \label{eq:observer_tip_wrench_bc}
\end{align}
interior consistency conditions
\begin{align}
\Lambda(s_a^+,t) & = \Lambda(s_a^-,t) - \check{\F}_{s_a}(t), \quad s_a\in S_1, \label{eq:observer_point_wrench_jump}\\
\eta(s_b^+,t) & = \eta(s_b^-,t) + \check{\eta}_{s_b}(t), \quad s_b\in S_2, \label{eq:observer_point_velocity_jump}
\end{align}
and
\begin{align}
\Lambda & =\K(\xi-\xi_o) + \D\dot{\xi} + \Lambda_{\text{act}} + \check{\Lambda}, \label{eq:observer_constitutive_law} \\
\F & = \diag\big(R^\top,R^\top\big)\F_G + \F_{\text{act}} + \check{\F}. \label{eq:observer_external_wrench}
\end{align}
The checked terms are correction inputs driven by estimation errors and selected to dissipate their energy. Here $S_1$ and $S_2$ denote the discrete locations of point-wrench and velocity corrections. The remaining terms provide the Cosserat rod model prediction. We retain both $\Lambda_{\text{act}}$ and $\F_{\text{act}}$ for generality, but use only the internal representation in this work.

The preceding energy analysis is a design principle, not a convergence proof. It concerns the energy of a rod with injected terms, whereas observer convergence concerns nonlinear estimation-error dynamics. Formal convergence results are available only for the boundary corrections \citep{zhengIJRR2026estimating}. For interior and distributed corrections, we use the same construction and assess convergence numerically and experimentally below. We define the correction terms as follows:
\begin{align}
    \intertext{\emph{Base-velocity correction:}}
    \check{\eta}_0(t) & = \Gamma_0\big(\Lambda(0,t)-\bar{\Lambda}_0(t)\big), \label{eq:base_velocity_injection}\\
    \intertext{\emph{Tip-wrench correction:}}
    \check{\F}_{\L}(t) & = -\Gamma_{1,\text{P}}\big[\log \big(\bar{g}_{\L}^{-1}(t)g(\L,t)\big)\big]\ve \notag \\
    & \quad -\Gamma_{1,\text{D}}\big(\eta(\L,t)-\bar{\eta}_{\L}(t)\big), \label{eq:tip_wrench_injection}\\
    \intertext{\emph{Interior point-wrench correction:}}
    \check{\F}_{s_a}(t) & = -\Gamma_{a,\text{P}}\big[\log \big(\bar{g}_{s_a}^{-1}(t)g(s_a,t)\big)\big]\ve \notag \\
    & \quad -\Gamma_{a,\text{D}}\big(\eta(s_a,t)-\bar{\eta}_{s_a}(t)\big), \label{eq:point_wrench_injection}\\
    \intertext{\emph{Interior point-velocity correction:}}
    \check{\eta}_{s_b}(t) & = \Gamma_b\big(\Lambda(s_b,t)-\bar{\Lambda}_{s_b}(t)\big), \label{eq:velocity_injection}\\
    \intertext{\emph{Distributed external-wrench correction:}}
    \check{\F}(s,t) & = -\Gamma_{\text{ext},\text{P}}(s)\big[\log \big(\bar{g}^{-1}(s,t)g(s,t)\big)\big]\ve \notag \\
    & \quad -\Gamma_{\text{ext},\text{D}}(s)\big(\eta(s,t)-\bar{\eta}(s,t)\big), \label{eq:external_wrench_injection}\\
    \intertext{\emph{Distributed internal-wrench correction:}}
    \check{\Lambda}(s,t) & = \Gamma_{\text{int},\text{P}}(s)\big(\xi(s,t)-\bar{\xi}(s,t)\big) \notag \\
    & \quad +\Gamma_{\text{int},\text{D}}(s)\big(\dot{\xi}(s,t)-\dot{\bar{\xi}}(s,t)\big). \label{eq:internal_wrench_injection}
\end{align}

\subsection{Observer Modes and Practical Considerations}

The energy analysis motivates corrections driven by velocity, wrench, or strain-rate errors, which we call D modes. Adding proportional pose- or strain-error terms in \eqref{eq:tip_wrench_injection}, \eqref{eq:point_wrench_injection}, \eqref{eq:external_wrench_injection}, and \eqref{eq:internal_wrench_injection} yields proportional--derivative (PD) modes. The velocity corrections \eqref{eq:base_velocity_injection} and \eqref{eq:velocity_injection} are D modes only. We include the P term because it can reduce steady-state error under model uncertainty or unknown inputs \citep{zhengIJRR2026estimating}. Alternative configuration-error definitions are discussed in \citep{bullo2019geometric}.

We also classify corrections by where they enter the dynamics. External modes comprise boundary, interior-point, and distributed-external corrections, including point-velocity corrections. The distributed internal-wrench correction \eqref{eq:internal_wrench_injection} is an internal mode because it enters through the constitutive law. The two classes respond qualitatively differently to changes in correction location (Section~\ref{sec:simulation}).

A third distinction is spatial support. Point modes use isolated boundary or interior measurements and suit sparse sensors. Distributed modes act over an interval or the full rod and require dense measurements or accurate reconstruction of the measurement field.

Most corrections are internal or external wrenches and thus have a direct physical interpretation. The exception is the base and interior point-velocity corrections, which introduce formal velocity discontinuities and divide the rod into independently moving segments. To avoid exposing this artifact in the reported estimate, we reconstruct the configuration $g$ from \eqref{eq:construct_g_from_xi} and compute the pose-reconstructed body velocity
\begin{equation}
    \eta_{g}
    =
    (g^{-1}\dot{g})\ve,
    \label{eq:pose_reconstructed_velocity}
\end{equation}
which follows from \eqref{eq:kinematics}. We use $\eta_g$ as a kinematically continuous estimate for reporting and measurement comparison. The time integrator retains the dynamic state $\eta$.

Finally, material damping $D$ in \eqref{eq:observer_constitutive_law} is optional but may improve numerical stability. Simulations show little effect on observer performance because convergence is driven mainly by the correction inputs. We therefore sometimes include small artificial damping.

\subsection{Observer Gain Selection}
\label{sec:observer_gain_selection}
We first recall the boundary-observer results of \citep{zhengIJRR2026estimating}, derived from a linear approximation of the Cosserat rod PDE.

When the model is known, either the base-velocity correction \eqref{eq:base_velocity_injection} or the D mode of the tip-wrench correction \eqref{eq:tip_wrench_injection} ensures exponential convergence. A unique optimal gain exists. Both smaller and larger gains yield slower convergence. For a balanced Cosserat rod, whose inertia and stiffness eigenvalues have comparable scales, the reference gains are
\begin{align}   \label{eq:ref_gain}
\begin{split}
    \Gamma_0    & = K^{-\frac{1}{2}}\big(K^{\frac{1}{2}} M^{-1} K^{\frac{1}{2}}\big)^{\frac{1}{2}} K^{-\frac{1}{2}}, \\
    \Gamma_{1,\text{D}}    & = K^{\frac{1}{2}}\big(K^{-\frac{1}{2}} M K^{-\frac{1}{2}}\big)^{\frac{1}{2}} K^{\frac{1}{2}} = (\Gamma_0)^{-1}.
\end{split}
\end{align}
If $M$ and $K$ are diagonal, these expressions simplify to
\begin{align}   \label{eq:ref_gain_diagonal}
\begin{split}
    \Gamma_0 = (MK)^{-\frac{1}{2}}, \quad
    \Gamma_{1,\text{D}} = (MK)^{\frac{1}{2}}.
\end{split}
\end{align}
These reference values closely approximate gains found by direct search \citep{zhengIJRR2026estimating}. For notational simplicity, we assume diagonal $M$ and $K$ below. The same principles apply to general matrices after diagonalization. We parameterize the angular and linear gains as
\begin{align}
    &\Gamma_{0m} = \gamma_m (M_aK_a)^{-\frac{1}{2}},  &  &\Gamma_{1w} = \gamma_w (M_aK_a)^{\frac{1}{2}}, \\
    &\Gamma_{0n} = \gamma_n (M_lK_l)^{-\frac{1}{2}},  &  &\Gamma_{1v} = \gamma_v (M_lK_l)^{\frac{1}{2}}, \\
    &\Gamma_0 = \frac{1}{2}\diag(\Gamma_{0m},\Gamma_{0n}), &  &\Gamma_{1,\text{D}} = \frac{1}{2}\diag(\Gamma_{1w},\Gamma_{1v}),
\end{align}
where the factor $\tfrac{1}{2}$ averages the angular and linear channels, which carry the same information in the Kirchhoff regime. We can search the positive scaling factors $\gamma_m,\gamma_n,\gamma_w,\gamma_v$ one at a time because the gain dependence is convex and, for a planar Kirchhoff rod, the angular and linear components determine each other.

Under model uncertainty or unknown inputs, D modes can exhibit large steady-state errors. Adding P reduces these errors \citep{zhengIJRR2026estimating} but requires an additional gain. Here, we propose a tuning heuristic based on a forced spring--mass system. Both systems exchange kinetic and elastic potential energy.

Consider the forced spring--mass system
\begin{align}
    m\ddot{x} + kx = F,
\end{align}
where $m$ is the mass, $k$ is the physical spring stiffness, and the PD input is $F=-\Gamma_{\text{P}} x - \Gamma_{\text{D}} \dot{x}$. The fastest non-oscillatory convergence occurs at critical damping, where
\begin{align}   \label{eq:spring_mass_Gamma_D}
    \Gamma_{\text{D}} = 2\sqrt{m(k+\Gamma_{\text{P}})},
\end{align}
For fixed $\Gamma_{\text{P}}$, larger or smaller $\Gamma_{\text{D}}$ produces over- or under-damping, respectively. This motivates a one-dimensional search for the D gain.

When $\Gamma_{\text{P}}=0$, \eqref{eq:spring_mass_Gamma_D} reduces to $\Gamma_{\text{D}}=2\sqrt{mk}$, which has the same scaling as the boundary gain in \eqref{eq:ref_gain_diagonal}. We therefore parameterize the observer P gain as $\Gamma_{\text{P}}=\gamma_{\text{P}}\K$ and apply this choice to all PD modes in \eqref{eq:tip_wrench_injection}, \eqref{eq:point_wrench_injection}, \eqref{eq:external_wrench_injection}, and \eqref{eq:internal_wrench_injection}.

Simulations below show a similar gain dependence for the Cosserat rod observer. This supports efficient D-gain searches at each selected P gain, including zero for D modes. The remaining choice, $\Gamma_{\text{P}}$, sets the relative trust in measurements and the model. Related methods select gains from measurement and model uncertainty \citep{lilge2022continuum, ferguson2024unified, teetaert2025StochasticFrameworkContinuousTime}, but use simplified, non-dynamic Cosserat rod models. A principled P-gain rule remains future work. In practice, we start small and increase the P gain until the steady-state error is acceptable.

\section{Numerical Implementation}
\label{sec:numerical_implementation}

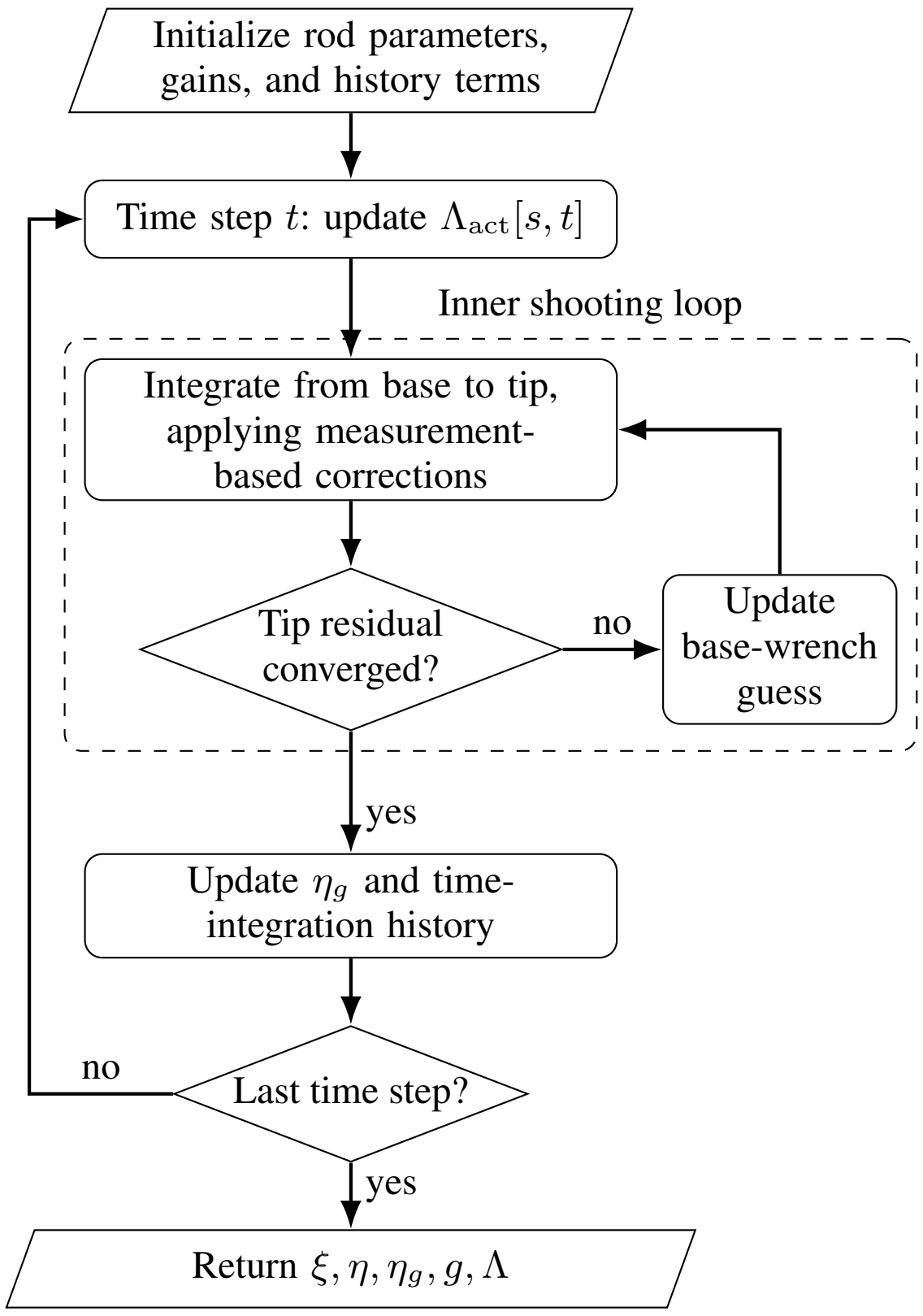
\begin{figure}[!htbp]
\small
\centering
\begin{tikzpicture}[
    node distance = 5.4mm,
    >=Latex,
    line/.style = {draw, -Latex, thick},
    block/.style = {draw, rounded corners, align=center, text width=41.4mm,
                    minimum height=6.3mm, inner sep=2.7pt},
    decision/.style = {draw, diamond, aspect=2.6, align=center, inner sep=0.9pt,
                       minimum width=25.2mm},
    io/.style = {draw, trapezium, trapezium left angle=70, trapezium right angle=110,
                 align=center, text width=37.8mm, minimum height=6.3mm, inner sep=2.7pt},
    loopbox/.style = {draw, dashed, rounded corners, inner sep=4.5pt}
]

\node[io] (input) {Initialize rod parameters, gains, and history terms};
\node[block, below=of input] (act) {Time step $t$: update $\Lambda_{\mathrm{act}}[s,t]$};
\node[block, below=8.1mm of act] (march) {Integrate from base to tip, applying measurement-based corrections};
\node[decision, below=of march] (conv) {Tip residual\\ converged?};
\node[block, right=8.1mm of conv, text width=17.1mm] (update) {Update base-wrench guess};
\node[block, below=9.9mm of conv] (history) {Update $\eta_{g}$ and time-integration history};
\node[decision, below=of history] (done) {Last time step?};
\node[io, below=of done] (output) {Return $\xi,\eta,\eta_{g},g,\Lambda$};

\draw[line] (input) -- (act);
\draw[line] (act) -- (march);
\draw[line] (march) -- (conv);
\draw[line] (conv) -- node[above, pos=0.5] {no} (update);
\draw[line] (update.north) |- (march.east);
\draw[line] (conv) -- node[right, pos=0.72] {yes} (history);
\draw[line] (history) -- (done);
\draw[line] (done) -- node[right, pos=0.4] {yes} (output);
\draw[line] (done.west) -- node[above] {no} ++(-11.7mm,0) |- (act.west);

\node[loopbox, fit=(march)(conv)(update),
      label={[align=center, xshift=8.1mm]above:Inner shooting loop}] {};

\end{tikzpicture}
\caption{Shooting-based implementation. At each time step, the inner loop adjusts the base wrench until the tip boundary condition is satisfied. The accepted state updates the reported velocity and time-integration history. Implementation details and both algorithms are given in Appendix~\ref{sec:implementation_details}.}
\label{fig:observer_flowchart}
\end{figure}

The observer retains the Cosserat rod PDE structure and hence can be implemented using existing rod solvers~\citep{mathew2022sorosim,till2019real,grazioso2019geometrically,naughton2021ElasticaCompliantMechanics,shentu2026rigid}. This is a major advantage of our approach. We use shooting for its computational efficiency and straightforward handling of measurement-based corrections at arbitrary spatial locations, coupled with implicit time stepping (Fig.~\ref{fig:observer_flowchart}).

At each time step, the outer loop uses the integration history and current inputs and measurements to formulate a spatial boundary-value problem. The inner shooting loop repeatedly integrates from base to tip with measurement-based corrections, adjusting the base wrench until the tip boundary condition is satisfied. The outer loop then accepts the solution, computes the reported estimates, and updates the history for the next step. Appendix~\ref{sec:implementation_details} provides the derivation, numerical methods, and both algorithms.

\section{Simulation Study}
\label{sec:simulation}

\subsection{Simulation Setup}

We simulate a planar spring-steel rod (effectively Kirchhoff) hanging under gravity, with the properties in Table~\ref{tab:robot_parameter}, 33 spatial nodes including both ends, and a $1/30~\mathrm{s}$ time step. Releasing a holding force at the tip produces free oscillations that serve as ground truth. The observer starts straight and is expected to converge to this motion through its correction terms. The estimation error is the maximum position error over the arclength, and convergence is quantified by an exponential fit to its decay. The resulting time constant $\alpha$ is smaller for faster convergence.

We study each correction separately, varying gain and location. Gain factors scale the inertia- and stiffness-based reference matrices in Section~\ref{sec:observer_gain_selection}. For internal correction, we use angular strain alone because linear strain is constant. For the other families, we report only the full (combined angular and linear) corrections to save space, as the individual angular and linear corrections exhibit similar properties.

\begin{table}[h]
\caption{Robot parameters. Geometry and datasheets supply nominal geometric and material values. No nominal or measured damping ratio $\D/\K$ is available. We set it to zero for the simulated rod and to a relatively large value for the NiTi tube to enhance numerical stability.}
\small
\setlength{\tabcolsep}{4pt}
\renewcommand{\arraystretch}{1.2}
    \centering
    \begin{tabular}{lcc}
        \hline
        Parameter & Spring steel rod & NiTi tube \\
        \hline
        Length & $0.6~\mathrm{m}$ & $0.48~\mathrm{m}$ \\
        Outer radius & $0.8~\mathrm{mm}$ & $1.0095~\mathrm{mm}$ \\
        Inner radius & $0~\mathrm{mm}$ & $0.7435~\mathrm{mm}$ \\
        Density & $7.87\times10^3~\mathrm{kg/m^3}$ & --- \\
        Young's modulus & $200~\mathrm{GPa}$ & $30$--$70~\mathrm{GPa}$ \\
        Poisson's ratio & $0.33$ & $0.33$ \\
        Damping $\D/\K~(\mathrm{s})$ & $0$ & $0.05$ \\
        \hline
    \end{tabular}
    \label{tab:robot_parameter}
\end{table}

\subsection{Gain Convexity and PD Tuning}

\begin{figure*}[p]
    \centering
    \begin{subfigure}[t]{0.24\textwidth}
        \centering
        \includegraphics[width=\linewidth]{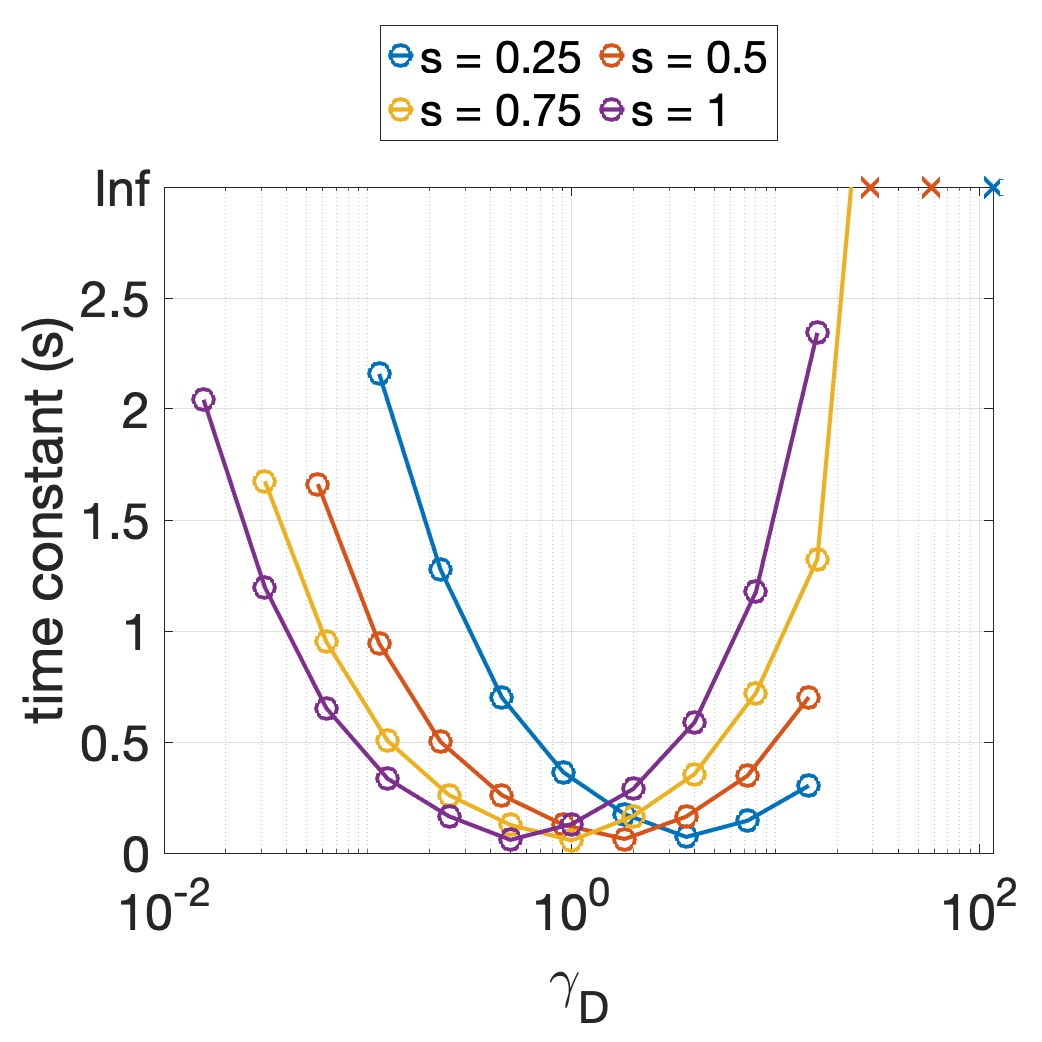}
        \caption{Point wrench, D mode.}
        \label{fig:gain_summary_point_d}
    \end{subfigure}
    \hfill
    \begin{subfigure}[t]{0.24\textwidth}
        \centering
        \includegraphics[width=\linewidth]{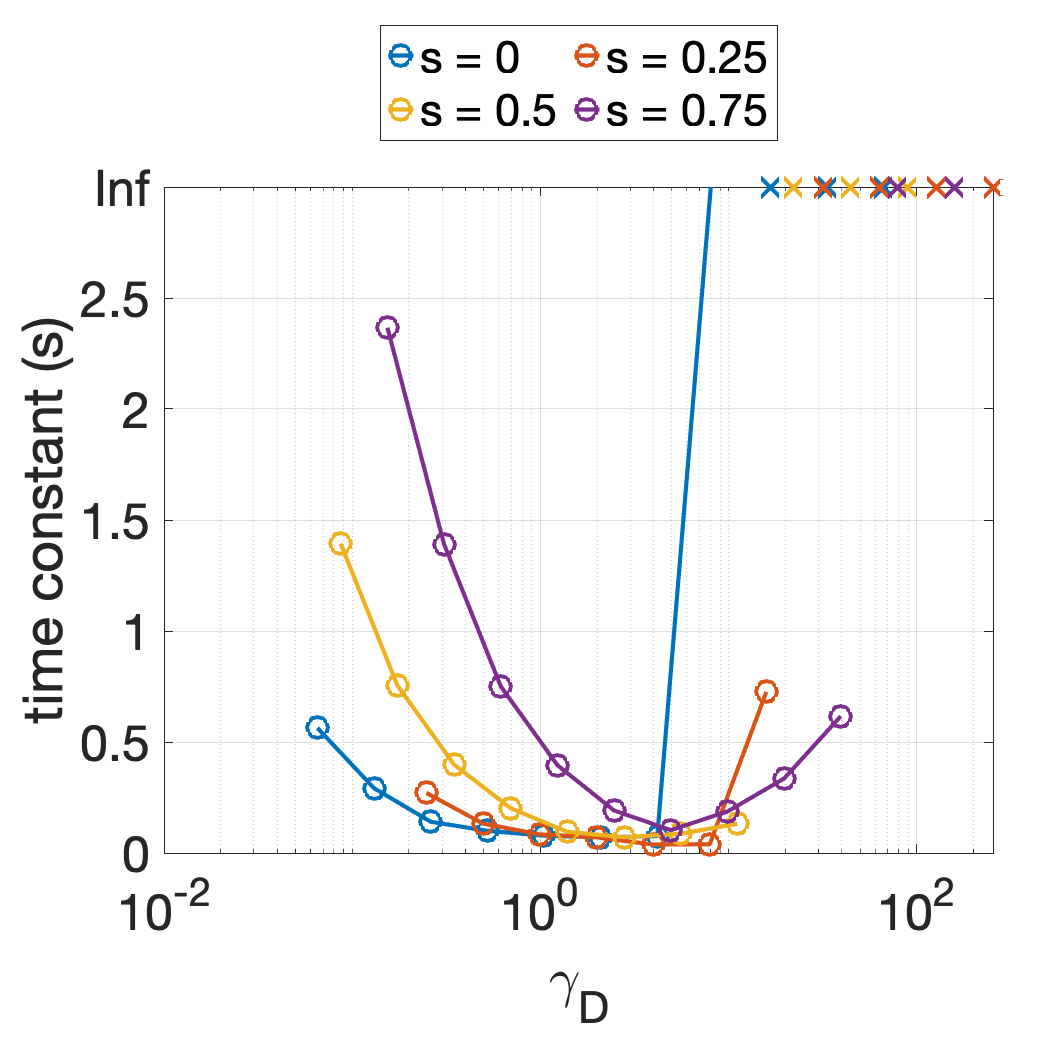}
        \caption{Point velocity, D mode.}
        \label{fig:gain_summary_velocity_d}
    \end{subfigure}
    \hfill
    \begin{subfigure}[t]{0.24\textwidth}
        \centering
        \includegraphics[width=\linewidth]{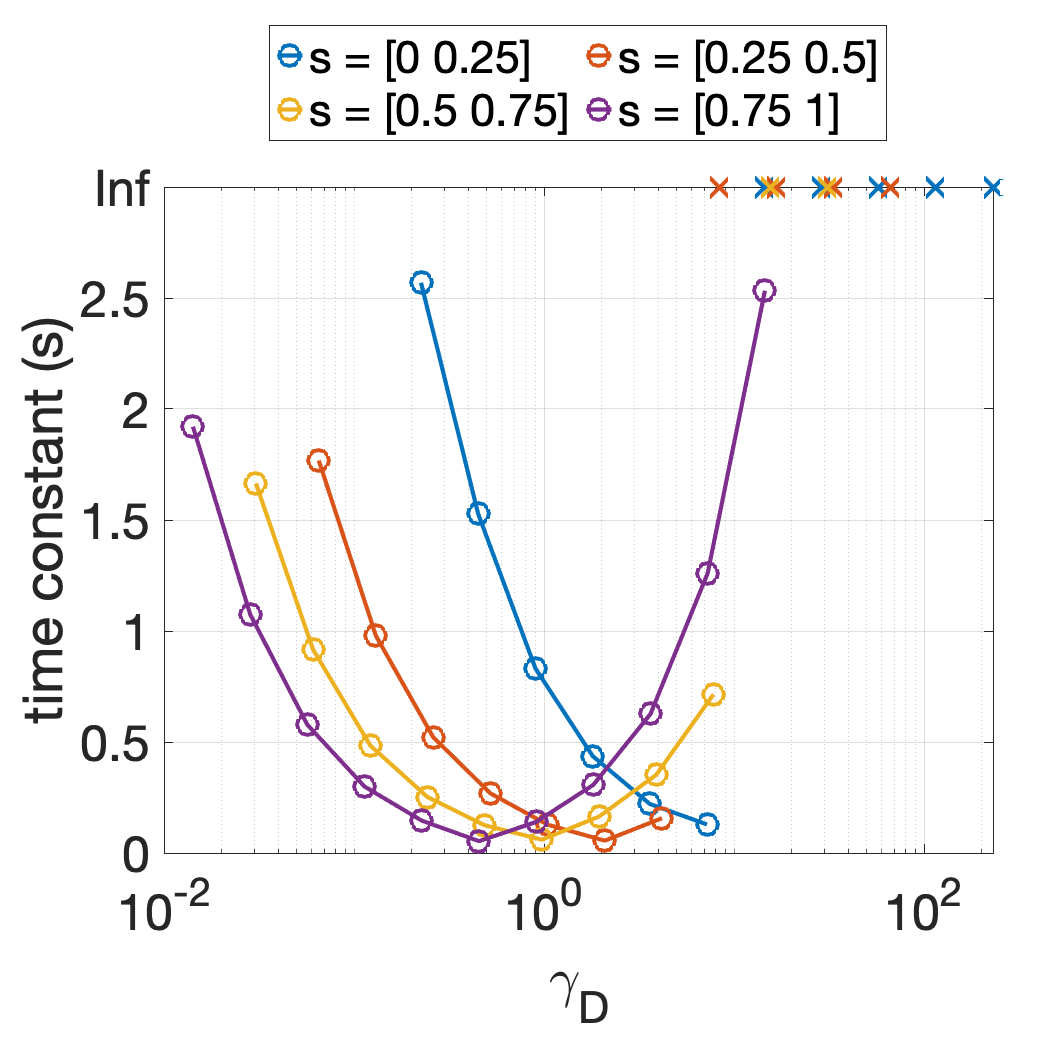}
        \caption{External wrench, D mode.}
        \label{fig:gain_summary_external_d}
    \end{subfigure}
    \hfill
    \begin{subfigure}[t]{0.24\textwidth}
        \centering
        \includegraphics[width=\linewidth]{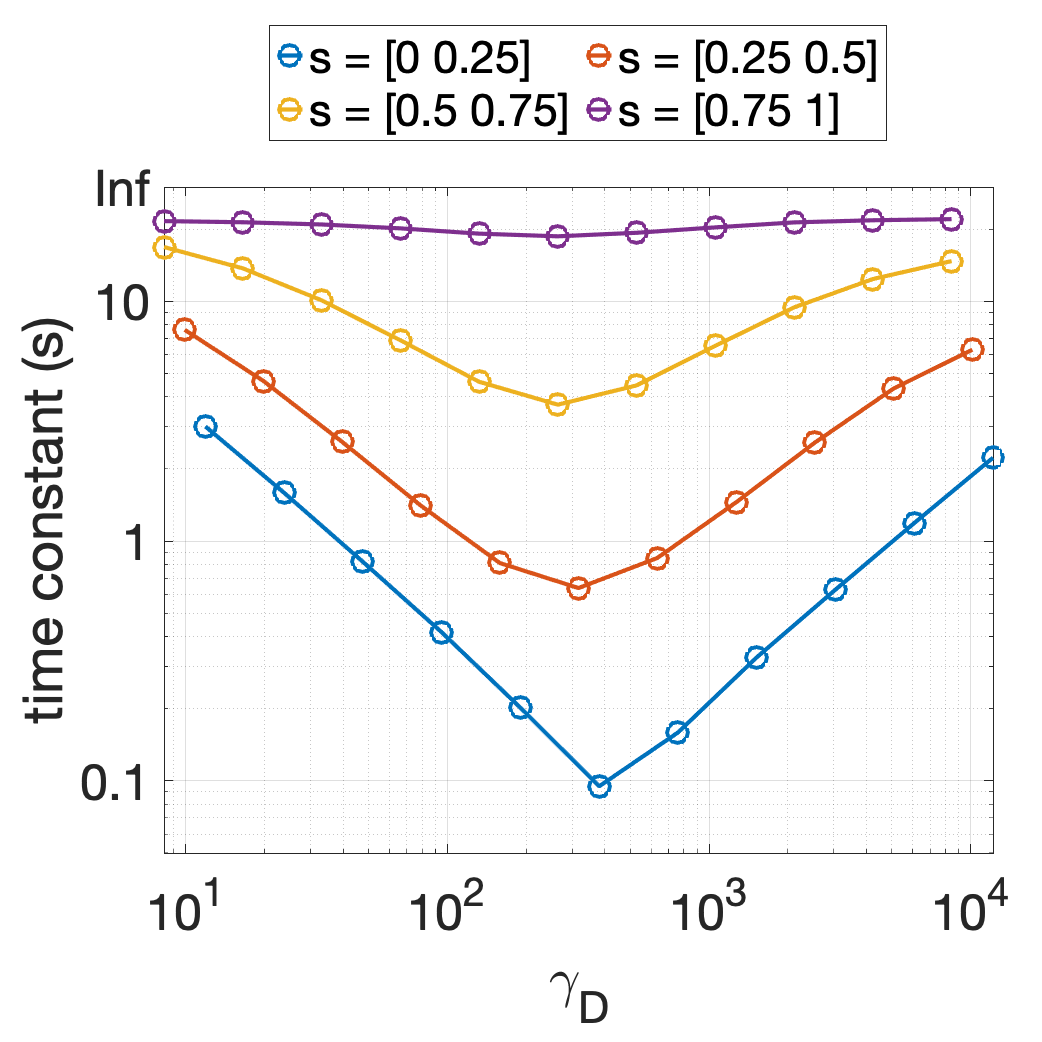}
        \caption{Internal wrench, D mode.}
        \label{fig:gain_summary_internal_d}
    \end{subfigure}

    \begin{subfigure}[t]{0.24\textwidth}
        \centering
        \includegraphics[width=\linewidth]{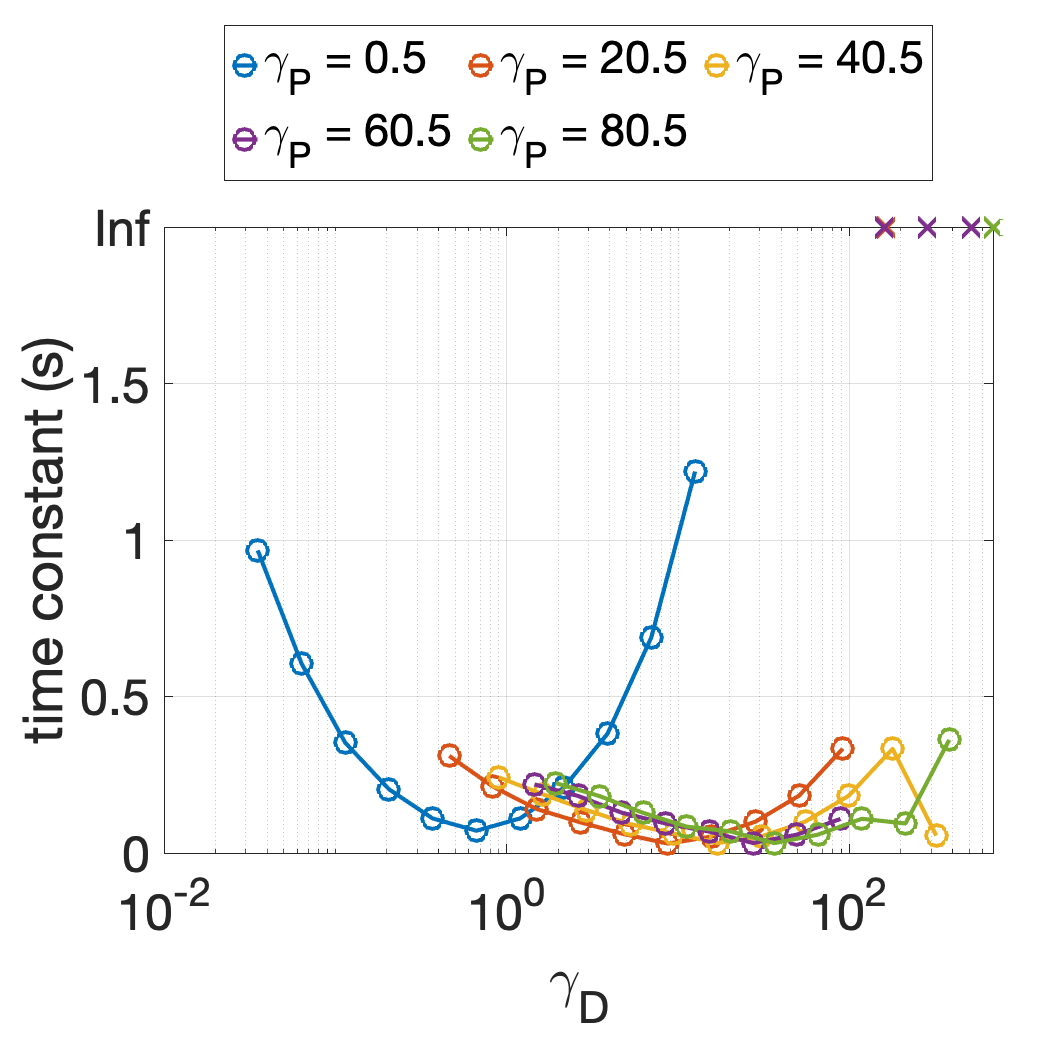}
        \caption{Point wrench, PD mode.}
        \label{fig:gain_summary_point_pd}
    \end{subfigure}
    \hfill
    \begin{subfigure}[t]{0.24\textwidth}
        \centering
        \includegraphics[width=\linewidth]{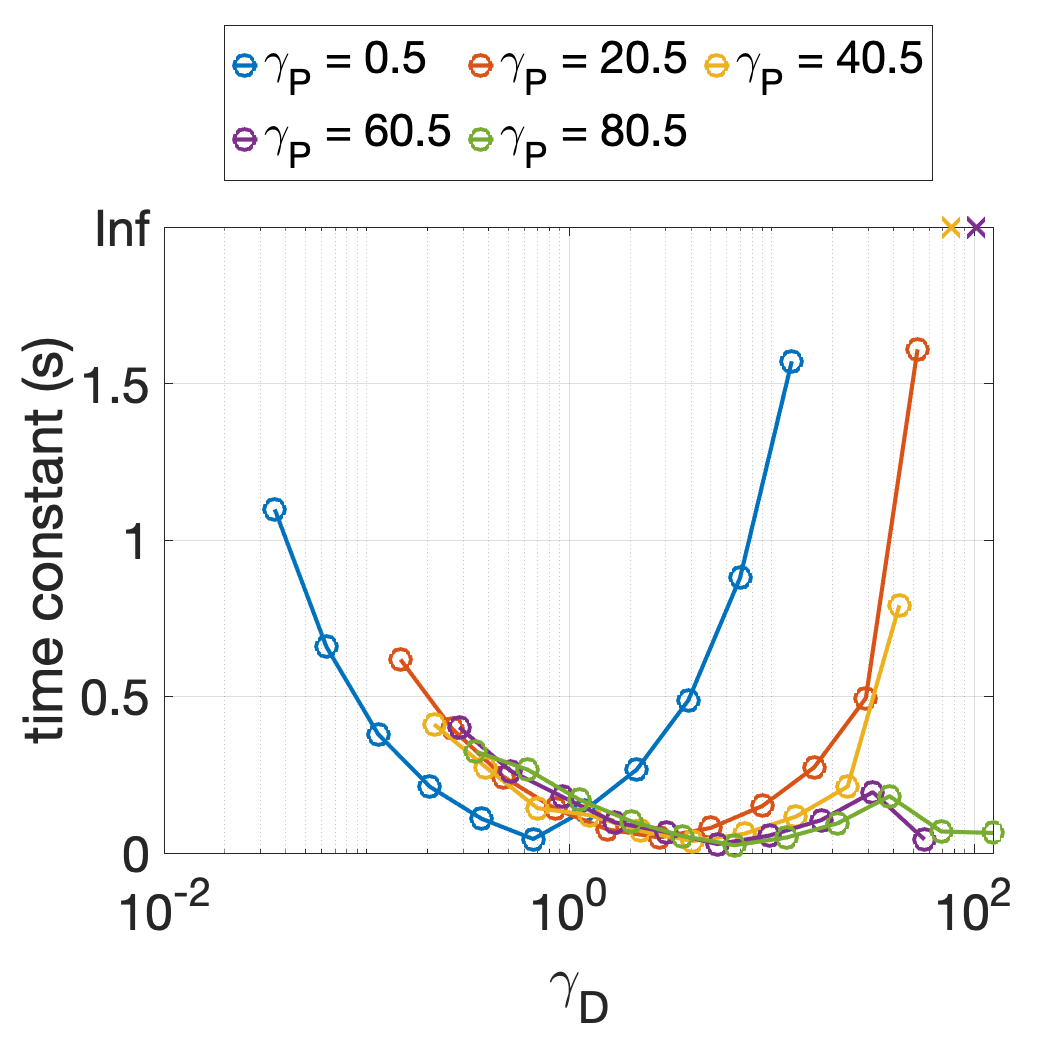}
        \caption{External wrench, PD mode.}
        \label{fig:gain_summary_external_pd}
    \end{subfigure}
    \hfill
    \begin{subfigure}[t]{0.24\textwidth}
        \centering
        \includegraphics[width=\linewidth]{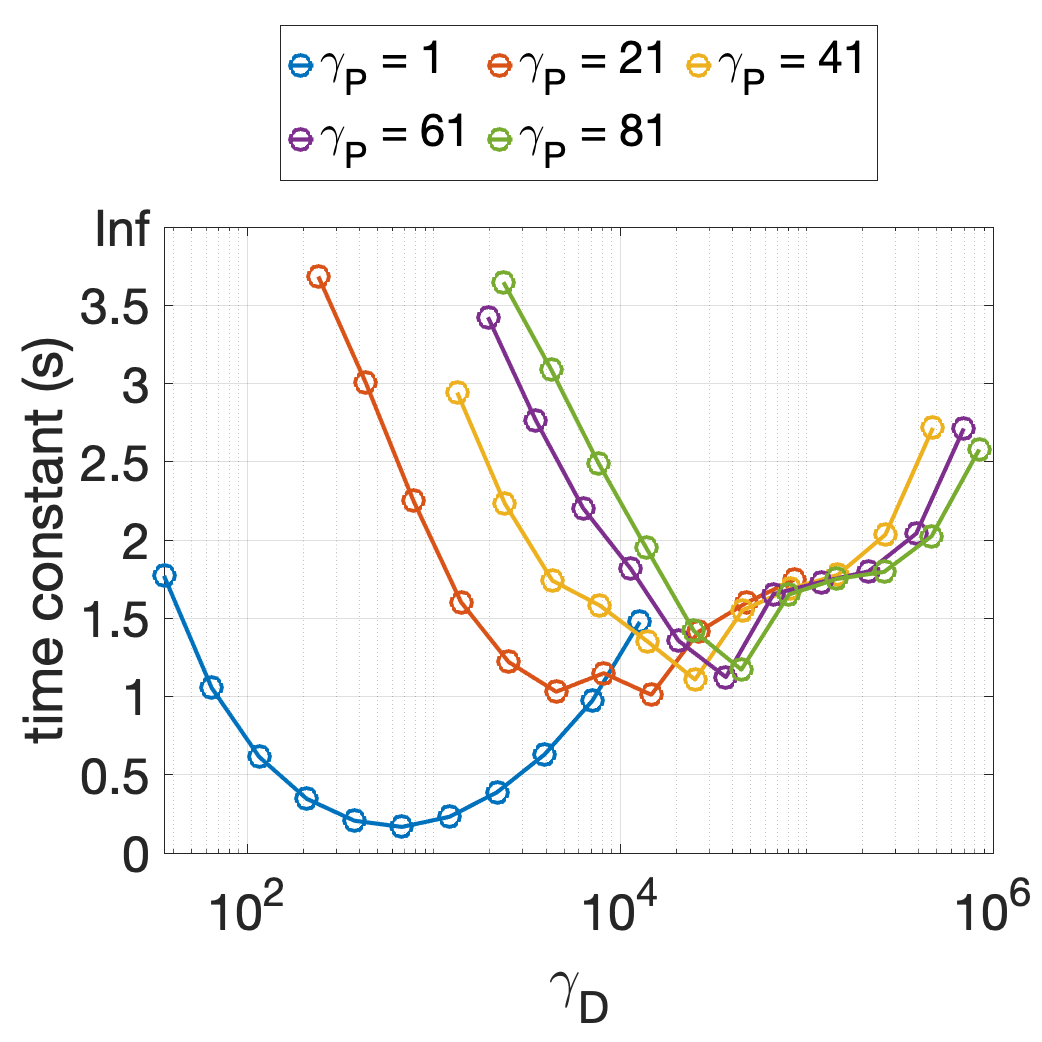}
        \caption{Internal wrench, PD mode.}
        \label{fig:gain_summary_internal_pd}
    \end{subfigure}
    \caption{Representative gain-convexity results for all four correction families in D modes (a--d) and the three wrench families in PD modes (e--g). Internal-wrench corrections use angular strain, and other families use combined angular and linear components. Colors denote locations or intervals in (a--d) and fixed P gains in (e--g), evaluated at the tip, over the distal quarter, and over the proximal quarter, respectively. Point-velocity correction is D-only. Top crosses indicate numerical failure.}
    \label{fig:gain_convexity_summary}
\end{figure*}

Across the tested D modes and locations, the convergence time constant first decreases and then increases with D gain, giving a well-defined optimum (Fig.~\ref{fig:gain_convexity_summary}). This extends the boundary-observer result of \citep{zhengIJRR2026estimating} to interior and distributed corrections. The same convexity persists in PD modes at each fixed P-gain factor $\gamma_{\mathrm{P}}$, allowing a one-dimensional search for the optimal D gain. Insufficient or excessive damping slows convergence, and large gains may cause numerical failure.

\begin{figure*}[p]
    \centering
    \begin{subfigure}[t]{0.3\textwidth}
        \centering
        \includegraphics[width=\linewidth]{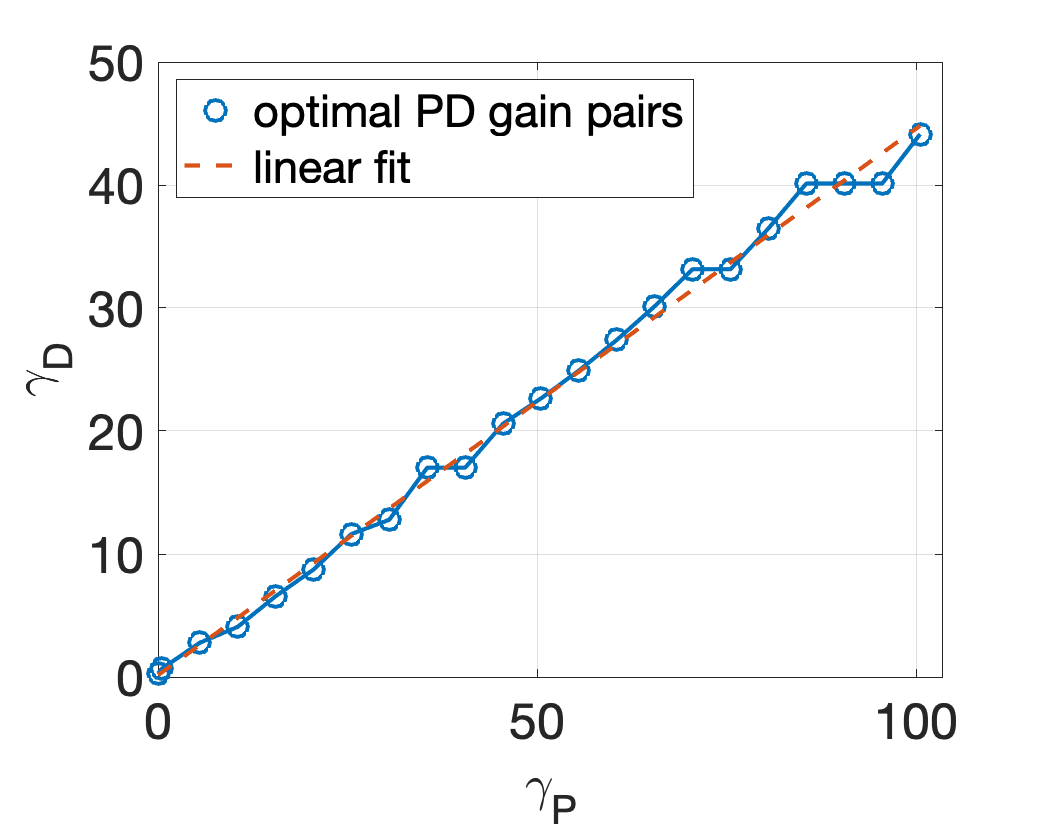}
        \caption{Point-wrench correction at the tip.}
        \label{fig:pd_optimal_d_vs_p_point}
    \end{subfigure}
    \hfill
    \begin{subfigure}[t]{0.3\textwidth}
        \centering
        \includegraphics[width=\linewidth]{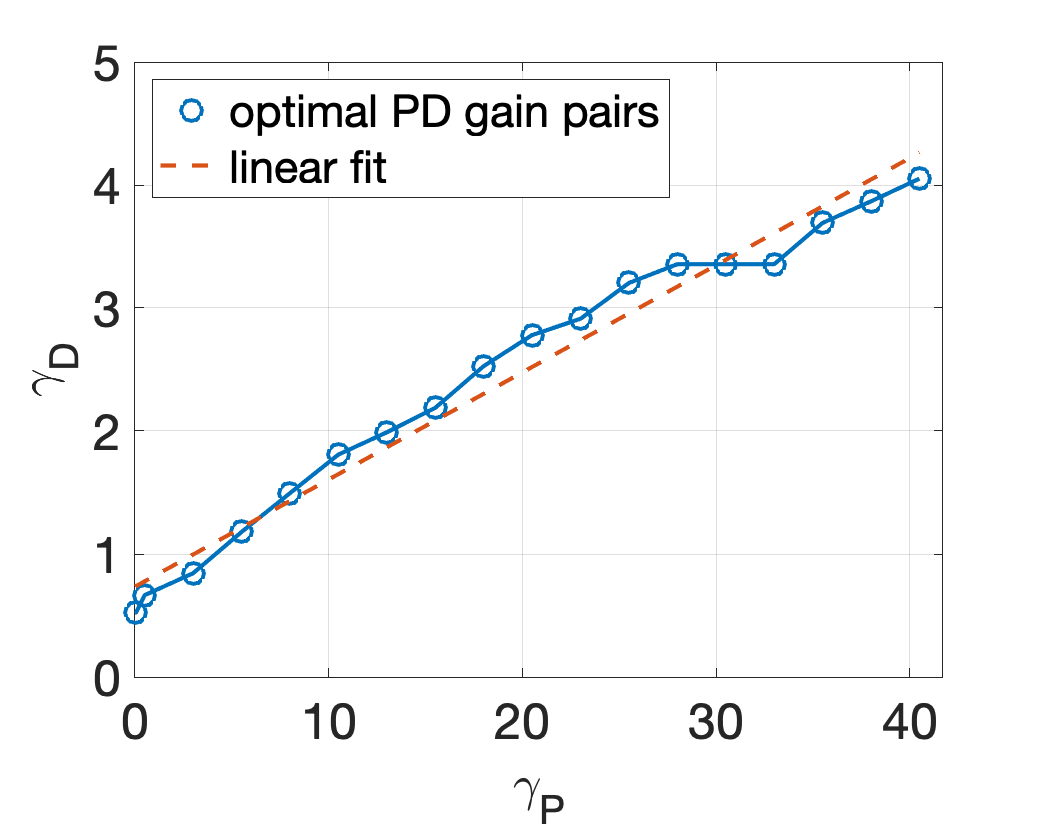}
        \caption{External-wrench correction over the distal quarter.}
        \label{fig:pd_optimal_d_vs_p_external}
    \end{subfigure}
    \hfill
    \begin{subfigure}[t]{0.3\textwidth}
        \centering
        \includegraphics[width=\linewidth]{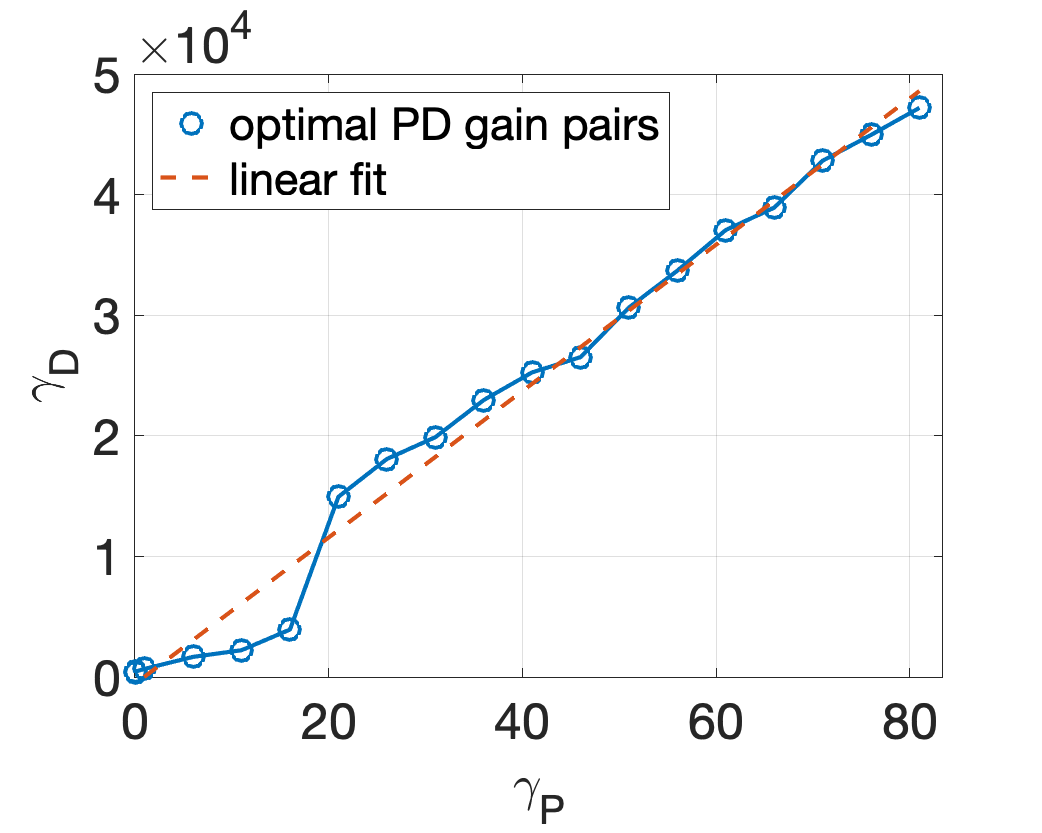}
        \caption{Internal-wrench correction over the proximal quarter.}
        \label{fig:pd_optimal_d_vs_p_internal}
    \end{subfigure}
    \caption{Optimal D-gain factor $\gamma_{\mathrm{D}}^\star$ versus P-gain factor $\gamma_{\mathrm{P}}$ for representative well-conditioned PD corrections. Markers show optima from D-gain sweeps, and lines show empirical linear fits.}
    \label{fig:pd_optimal_d_vs_p}
\end{figure*}

For each selected P gain, we minimize $\alpha$ over $\gamma_{\mathrm{D}}$ to obtain $\gamma_{\mathrm{D}}^\star$. These searches reveal that the optimum grows approximately linearly with P gain for point-wrench, distributed external-wrench, and internal-wrench corrections at their informative ends (Fig.~\ref{fig:pd_optimal_d_vs_p}). We therefore fit
\begin{align}\label{eq:pd_linear_fit}
    \gamma_{\mathrm{D}}^\star \approx a\gamma_{\mathrm{P}}+b,
\end{align}
with coefficients specific to each correction family. The linear relation is empirical, as the spring--mass analogy predicts square-root scaling. This difference may be related to the rod's Kirchhoff constraint. Once a few D-gain sweeps have calibrated the fit, PD tuning within the tested range reduces to selecting only the P gain, with the D gain set directly from \eqref{eq:pd_linear_fit}. The P gain controls the model--measurement trade-off, as discussed in Section~\ref{sec:observer_gain_selection}.

\begin{figure*}[p]
    \centering
    \begin{subfigure}[t]{0.3\textwidth}
        \centering
        \includegraphics[width=\linewidth]{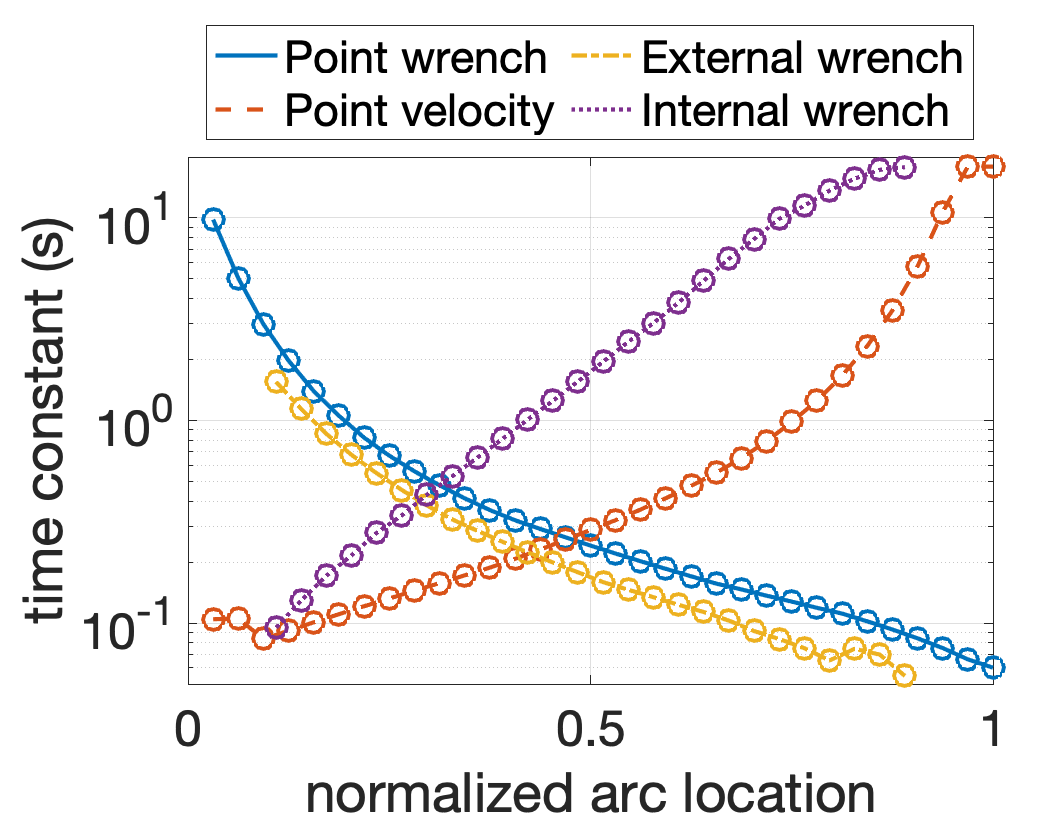}
        \caption{Fixed-gain convergence.}
        \label{fig:spatial_fixed_summary}
    \end{subfigure}
    \hfill
    \begin{subfigure}[t]{0.3\textwidth}
        \centering
        \includegraphics[width=\linewidth]{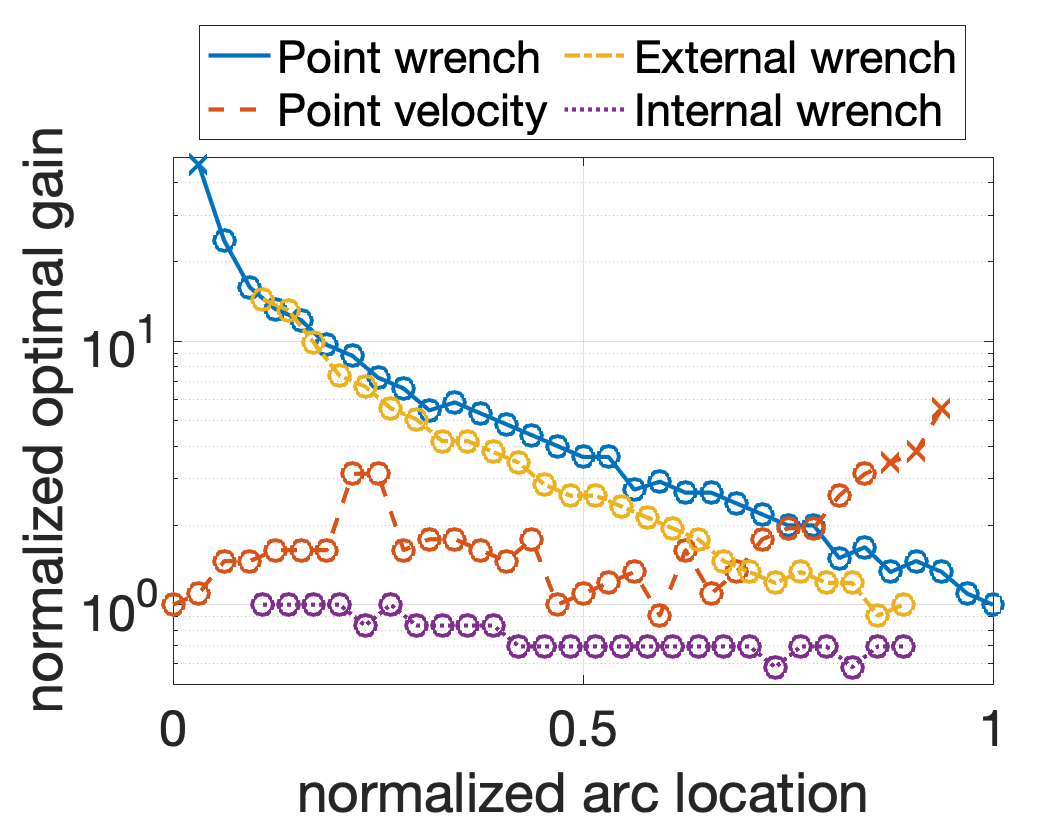}
        \caption{Normalized optimal gain.}
        \label{fig:spatial_gain_summary}
    \end{subfigure}
    \hfill
    \begin{subfigure}[t]{0.3\textwidth}
        \centering
        \includegraphics[width=\linewidth]{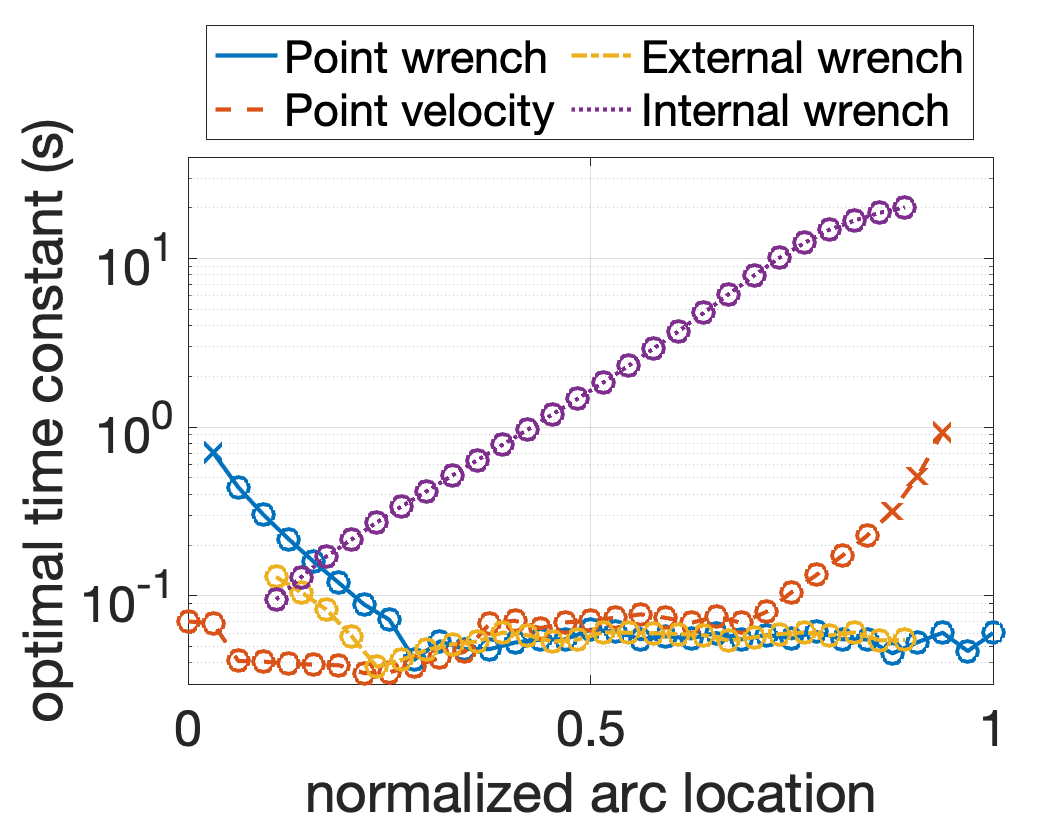}
        \caption{Retuned convergence.}
        \label{fig:spatial_retuned_summary}
    \end{subfigure}
    \caption{Spatial dependence for all four D-mode correction families. Panel (a) shows convergence with gains fixed at each family's informative-end optimum, (b) normalized optimal gains, and (c) convergence with gains retuned at each location. Gains in (b) are normalized by the last sampled value for point- and external-wrench corrections and the first for point-velocity and internal-wrench corrections. Arclength denotes the normalized point location or centre of an eight-node correction window. Circles in (a) mark fixed-gain evaluations. In (b,c), circles mark verified minima and crosses successful samples without a verified local minimum. All vertical axes are logarithmic.}
    \label{fig:spatial_comparison}
\end{figure*}

\subsection{Measurement Location}

Figure~\ref{fig:spatial_comparison} compares spatial dependence across all four correction families. We either fix the D gain at its optimum for the informative end or retune it at each location. With the gain fixed, convergence slows as measurements move away from their informative ends. Velocity-driven point-wrench and distributed external-wrench corrections favor the tip. Wrench-driven point-velocity and strain-driven internal-wrench corrections favor the base. These trends follow the simulated motion. Velocity vanishes at the clamped base, while internal wrench and bending strain vanish near the free tip.

Retuning largely compensates for this slowdown in external corrections, including point-velocity correction. Convergence speed stays nearly constant over much of the rod. However, the required gain rises rapidly toward the ill-conditioned end. The resulting large corrections can cause numerical instability. Numerical failure may then prevent a verified optimum. Retuning offers little improvement for internal-wrench correction. Its optimal gain varies by less than a factor of two, while its best achievable time constant grows approximately exponentially toward the tip. Its fixed-gain and retuned curves therefore nearly coincide.

Measurements should therefore be placed near their informative ends. For external corrections, this avoids the large gains needed to compensate for poor placement and the associated risk of numerical instability. For internal correction, favorable placement improves convergence in a way that gain retuning cannot.

\section{Experimental Validation}
\label{sec:experiment}

We now test the framework on a physical robot with approximate calibration, unfiltered measurements, and gains reused across correction locations.

\subsection{Hardware Setup}
\label{sec:experimental_setup}

\begin{figure}[t]
    \centering
    \includegraphics[width=0.6\columnwidth]{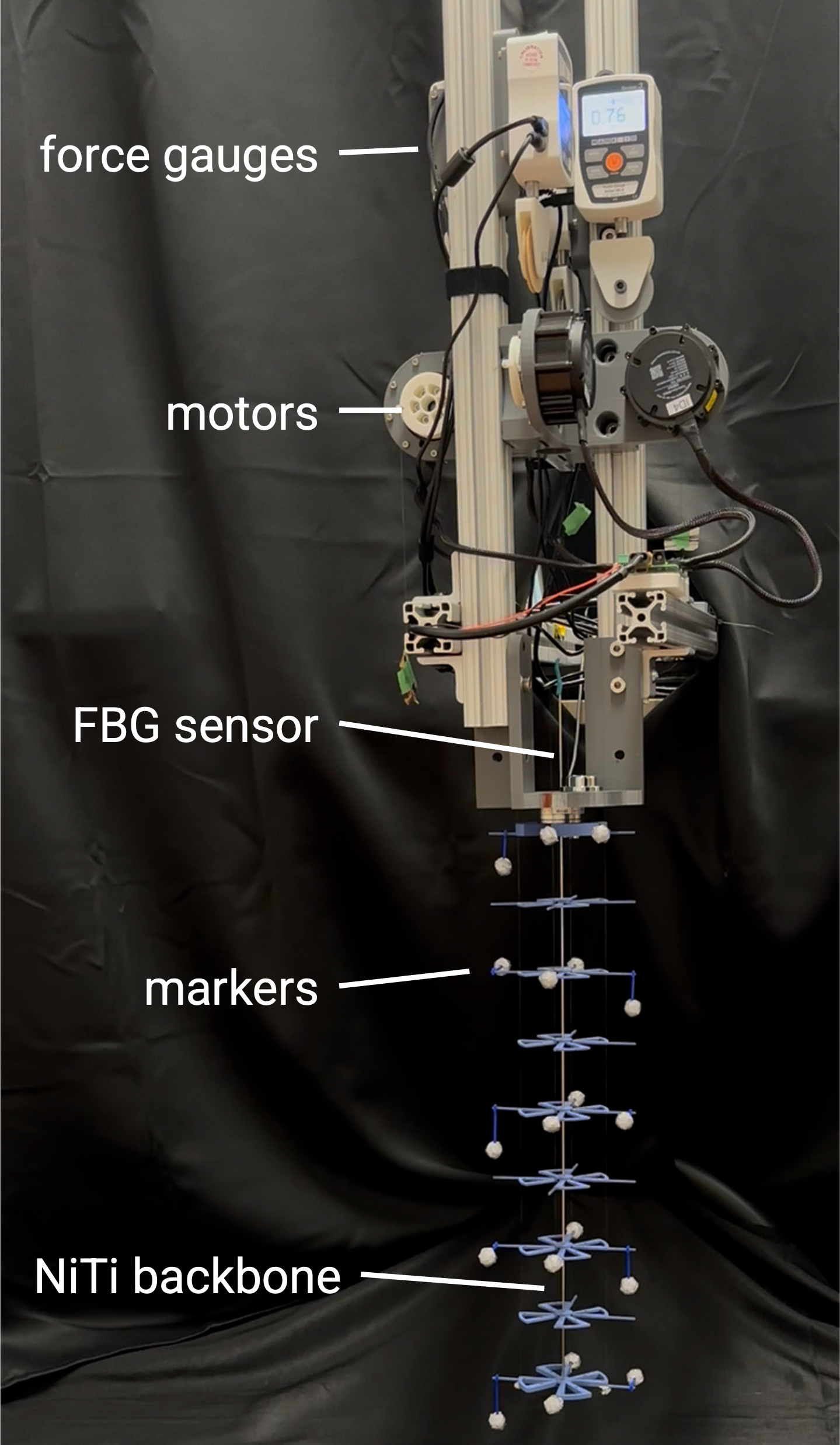}
    \caption{Tendon-driven continuum robot and sensing setup, showing the NiTi backbone, motors, inline force gauges, FBG sensor, and motion-capture markers.}
    \label{fig:robot_sensor}
\end{figure}

Figure~\ref{fig:robot_sensor} shows the robot and its sensing setup. The single-segment tendon-driven robot has a NiTi tubular backbone and nine equally spaced disks, with nominal properties in Table~\ref{tab:robot_parameter}. It is mounted on a rigid frame. Four tendons attach to the distal disk and are independently actuated at the base. Inline force gauges (M3-5, Mark-10, New York, USA) measure tendon tensions at approximately \SI{335}{\hertz}, limited by serial request--response latency. A four-core FBG sensor with 26 draw-tower gratings (FBGS International, Belgium) measures backbone deformation at \SI{100}{\hertz}. We convert curvature magnitude and bending-plane angle to two bending-strain components. Torsional and linear strains are not directly measured. Before linear interpolation along arclength to the observer nodes, we shift strain samples by one grating to use the next grating's value because right-endpoint strain integration aligns better with the FBGS software’s shape reconstruction. An optical motion-capture system (OptiTrack, NaturalPoint, USA) tracks marker clusters on five disks at \SI{120}{\hertz} to measure cross-section poses. We compute strain rate from consecutive strain measurements and disk velocity from pose trajectories. All streams are recorded for offline validation and synchronized without filtering, using linear interpolation when sensor and observer sampling rates differ.

\subsection{System Parameter Calibration}

The disks, markers, and tendons make inertia and stiffness nonuniform. We approximate their effects using uniform effective density $\rho$ and Young's modulus $E$ with standard tube formulas for $\M$ and $\K$. Equivalently, we write
\begin{align*}
    \M = \beta_M \M_0, \qquad \K = \beta_K \K_0,
\end{align*}
where $\M_0$ and $\K_0$ are the nominal matrices from the tube geometry and nominal material constants, and $\beta_M$ and $\beta_K$ are unknown effective scaling factors.

\begin{figure*}[t]
    \centering
    \begin{subfigure}[t]{0.32\textwidth}
        \centering
        \includegraphics[width=\textwidth]{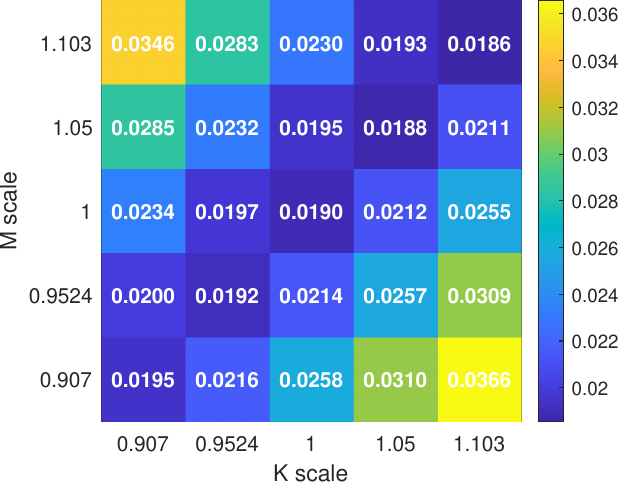}
        \caption{Free-oscillation calibration.}
        \label{fig:calib_free}
    \end{subfigure}
    \hfill
    \begin{subfigure}[t]{0.32\textwidth}
        \centering
        \includegraphics[width=\textwidth]{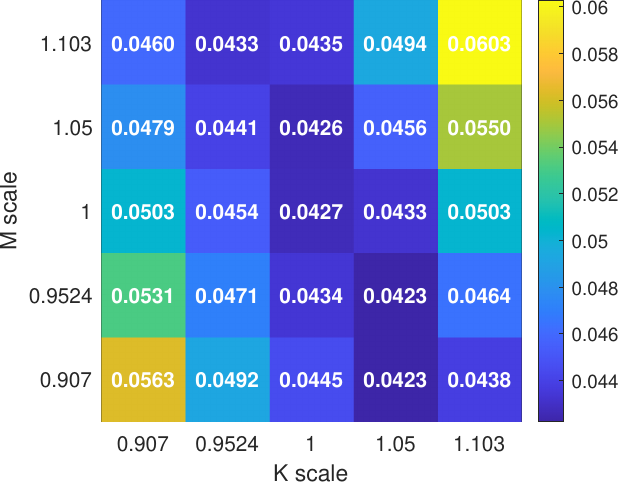}
        \caption{Tendon-driven calibration.}
        \label{fig:calib_tendon}
    \end{subfigure}
    \hfill
    \begin{subfigure}[t]{0.32\textwidth}
        \centering
        \includegraphics[width=\textwidth]{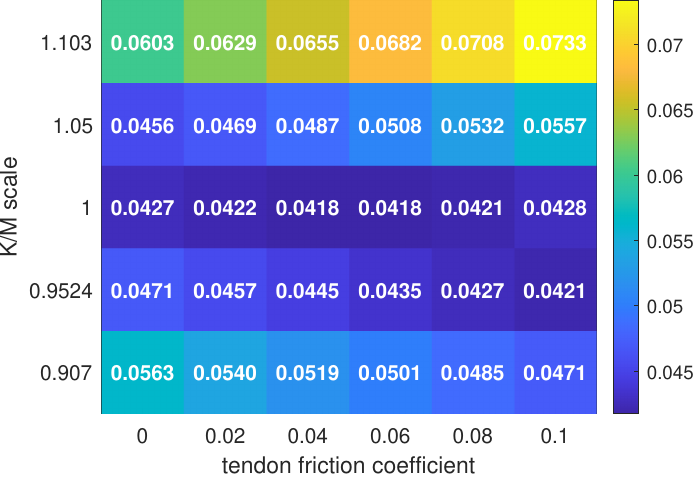}
        \caption{Friction sensitivity study.}
        \label{fig:calib_friction}
    \end{subfigure}
    \caption{Parameter-calibration sweeps based on the tip D observer. Axes are centered at their respective optima. The first two plots identify the effective inertia and stiffness scales from free-oscillation and tendon-driven data, while the third plot shows that the tendon friction coefficient has negligible influence on the estimation error over the tested range.}
    \label{fig:calibration_results}
\end{figure*}

We first sweep $\beta_M$ and $\beta_K$ using free oscillations without tendon input. For each pair, we run the tip D observer and compute its average steady-state error. D-mode sensitivity to model uncertainty makes this error a useful calibration criterion. The low-error valley follows joint scaling of $\M$ and $\K$ (Fig.~\ref{fig:calibration_results}\subref{fig:calib_free}). This suggests that the data mainly identify the stiffness-to-inertia ratio. Material damping has little effect here and is omitted.

To determine the two scales separately, we repeat the sweep with tendon-driven motion using the same tip D observer. The two low-error valleys are approximately orthogonal. Their intersection gives the calibrated scales, and hence effective density and Young's modulus (Fig.~\ref{fig:calibration_results}\subref{fig:calib_tendon}).

We also sweep tendon friction against the stiffness-to-inertia ratio (Fig.~\ref{fig:calibration_results}\subref{fig:calib_friction}). At the calibrated ratio, error changes little with friction over the tested range. Elsewhere, increased friction is partly offset by a lower stiffness-to-inertia ratio, indicating weak identifiability rather than absent friction. We therefore use one calibrated uniform model with zero tendon friction for all correction combinations.

\subsection{Experimental Protocol and Evaluation Metrics}
\label{sec:experimental_protocol_metrics}

We use six unfiltered recordings from the dataset released separately in \citep{gotelli2026multisensor}: circular, star-shaped, and Lissajous trajectories at slow and fast motor speeds. We exclude each recording's initial calibration sweep and evaluate the following \SI{60}{\second} of spatial motion. Average tip linear speeds are \SI{0.130}{\meter\per\second} for slow motion and \SI{0.395}{\meter\per\second} for fast motion. All observers share the model, initialization, discretization, and gains across recordings. We use 33 spatial nodes, including both ends, and a $1/30~\mathrm{s}$ time step. We use $\D=0.05\K$ for numerical stability because no nominal damping value is available for the tube.

Position error is evaluated at the reserved $s=3/4$ (node 25 of 33), where pose and velocity measurements are excluded from point-wrench corrections in every combination. The error is the Euclidean distance between the estimated and measured positions, expressed as a percentage of rod length. Reported mean errors are averaged over the three trajectory patterns within each speed group. The real-time factor (RTF) is the recording duration divided by the computation time, so an RTF above one indicates faster-than-real-time execution. All computations were performed on a 64-bit Windows workstation with a 13th-generation Intel\textsuperscript{\textregistered} Core\textsuperscript{\texttrademark} i9-13900 processor at \SI{2}{\giga\hertz} and \SI{64}{\giga\byte} of RAM.

\subsection{Validation of Combined Corrections}
\label{sec:combined_injection_validation}

Let $\mathrm{PW}^{\mathrm{D}}_j$ and $\mathrm{PW}^{\mathrm{PD}}_j$ denote point-wrench D- and PD-mode corrections at $s_j=j/4$, with $j\in\{1,2,4\}$ because the third quarter-point is reserved for evaluation. Similarly, $\mathrm{IW}^{\mathrm{D}}_j$ and $\mathrm{IW}^{\mathrm{PD}}_j$ denote internal-wrench corrections over $[(j-1)/4,j/4]$, with $j\in\{1,2,3,4\}$. Multiple indices denote simultaneous corrections from the same family, while a plus sign combines the two families. For example, $\mathrm{PW}^{\mathrm{PD}}_{2,4}+\mathrm{IW}^{\mathrm{PD}}_{1,2}$ uses poses at $s=1/2$ and $s=1$ together with strain measurements over the proximal half. Table~\ref{tab:injection_combination_results} reports 29 correction combinations. All reported combinations ran faster than real time on average, with group-mean RTFs of $2.56$--$4.53$.

\begin{table*}[t]
\caption{Results for 29 correction combinations at the reserved cross-section $s=3/4$. Errors are percentages of rod length. Error and RTF are averaged over three trajectories per speed group. Headings give the group-mean tip linear speed.}
\label{tab:injection_combination_results}
\centering
\scriptsize
\setlength{\tabcolsep}{3pt}
\renewcommand{\arraystretch}{1.5}
\begin{tabular}{lll|cc|cc|p{0.18\textwidth}}
\specialrule{1.2pt}{0pt}{0pt}
\multirow{2}{*}{Mode} & \multirow{2}{*}{Correction family} & \multirow{2}{*}{Combination} & \multicolumn{2}{c|}{Slow ($\bar{v}_{\mathrm{tip}}=\SI{0.130}{\meter\per\second}$)} & \multicolumn{2}{c|}{Fast ($\bar{v}_{\mathrm{tip}}=\SI{0.395}{\meter\per\second}$)} & \multirow{2}{*}{Insight} \\
\cline{4-7}
& & & Avg. (\%) & RTF & Avg. (\%) & RTF & \\
\specialrule{1.2pt}{0pt}{0pt}
\multirow{12}{*}{D} & \multirow{2}{*}{\shortstack{Point wrench\\Single location}} & $\mathrm{PW}^{\mathrm{D}}_{4}$ & 2.22 & 4.26 & 2.84 & 3.87 & \multirow{2}{0.18\textwidth}{Error varies little with the point-velocity location.} \\
 &  & $\mathrm{PW}^{\mathrm{D}}_{1}$ & 2.32 & 4.25 & 3.29 & 3.39 &  \\
\cline{2-8}
 & \multirow{2}{*}{\shortstack{Internal wrench\\Single interval}} & $\mathrm{IW}^{\mathrm{D}}_{1}$ & 2.35 & 4.39 & 3.22 & 3.77 & \multirow{2}{0.18\textwidth}{Error likewise varies little with interval location.} \\
 &  & $\mathrm{IW}^{\mathrm{D}}_{4}$ & 2.33 & 4.18 & 3.59 & 3.65 &  \\
\cline{2-8}
 & \multirow{2}{*}{\shortstack{Point wrench\\Multiple locations}} & $\mathrm{PW}^{\mathrm{D}}_{2,4}$ & 2.21 & 4.53 & 2.70 & 3.69 & \multirow{2}{0.18\textwidth}{Additional point locations reduce the error only slightly.} \\
 &  & $\mathrm{PW}^{\mathrm{D}}_{1,2,4}$ & 2.20 & 4.04 & 2.66 & 3.40 &  \\
\cline{2-8}
 & \multirow{2}{*}{\shortstack{Internal wrench\\Multiple intervals}} & $\mathrm{IW}^{\mathrm{D}}_{1,2}$ & 2.30 & 4.51 & 2.87 & 3.86 & \multirow{2}{0.18\textwidth}{Broader strain coverage reduces the error modestly.} \\
 &  & $\mathrm{IW}^{\mathrm{D}}_{1,2,3,4}$ & 2.24 & 4.33 & 2.74 & 3.94 &  \\
\cline{2-8}
 & \multirow{4}{*}{Multimodal} & $\mathrm{PW}^{\mathrm{D}}_{4}+\mathrm{IW}^{\mathrm{D}}_{1}$ & 2.22 & 4.21 & 2.74 & 3.70 & \multirow{4}{0.18\textwidth}{A distal point with full strain coverage gives the lowest D-mode error.} \\
 &  & $\mathrm{PW}^{\mathrm{D}}_{4}+\mathrm{IW}^{\mathrm{D}}_{1,2}$ & 2.19 & 4.12 & 2.59 & 3.76 &  \\
 &  & $\mathrm{PW}^{\mathrm{D}}_{4}+\mathrm{IW}^{\mathrm{D}}_{1,2,3,4}$ & 2.12 & 4.25 & 2.44 & 3.61 &  \\
 &  & $\mathrm{PW}^{\mathrm{D}}_{2,4}+\mathrm{IW}^{\mathrm{D}}_{1,2,3,4}$ & 2.11 & 4.23 & 2.37 & 3.20 &  \\
\specialrule{1.2pt}{0pt}{0pt}
\multirow{17}{*}{PD} & \multirow{3}{*}{\shortstack{Point wrench\\Single location}} & $\mathrm{PW}^{\mathrm{PD}}_{4}$ & 1.48 & 4.25 & 1.75 & 3.43 & \multirow{3}{0.18\textwidth}{The error falls markedly as the pose measurement moves toward the tip.} \\
 &  & $\mathrm{PW}^{\mathrm{PD}}_{2}$ & 1.66 & 4.07 & 2.12 & 3.28 &  \\
 &  & $\mathrm{PW}^{\mathrm{PD}}_{1}$ & 2.17 & 3.64 & 2.92 & 3.21 &  \\
\cline{2-8}
 & \multirow{4}{*}{\shortstack{Internal wrench\\Single interval}} & $\mathrm{IW}^{\mathrm{PD}}_{1}$ & 2.45 & 4.21 & 3.25 & 3.41 & \multirow{4}{0.18\textwidth}{Error varies little with strain-interval location, showing no monotonic trend.} \\
 &  & $\mathrm{IW}^{\mathrm{PD}}_{2}$ & 1.94 & 3.74 & 2.93 & 3.85 &  \\
 &  & $\mathrm{IW}^{\mathrm{PD}}_{3}$ & 2.11 & 4.43 & 3.30 & 3.31 &  \\
 &  & $\mathrm{IW}^{\mathrm{PD}}_{4}$ & 2.36 & 4.22 & 3.61 & 3.41 &  \\
\cline{2-8}
 & \multirow{3}{*}{\shortstack{Point wrench\\Multiple locations}} & $\mathrm{PW}^{\mathrm{PD}}_{2,4}$ & 1.19 & 4.00 & 1.33 & 3.21 & \multirow{3}{0.18\textwidth}{Adding proximal poses reduces the error, with diminishing returns.} \\
 &  & $\mathrm{PW}^{\mathrm{PD}}_{1,2}$ & 1.63 & 3.59 & 2.00 & 3.11 &  \\
 &  & $\mathrm{PW}^{\mathrm{PD}}_{1,2,4}$ & 1.08 & 3.61 & 1.19 & 2.56 &  \\
\cline{2-8}
 & \multirow{3}{*}{\shortstack{Internal wrench\\Multiple intervals}} & $\mathrm{IW}^{\mathrm{PD}}_{1,2}$ & 2.01 & 4.43 & 2.57 & 3.69 & \multirow{3}{0.18\textwidth}{Broader strain coverage reduces the error substantially.} \\
 &  & $\mathrm{IW}^{\mathrm{PD}}_{1,2,3}$ & 1.83 & 4.49 & 2.35 & 3.92 &  \\
 &  & $\mathrm{IW}^{\mathrm{PD}}_{1,2,3,4}$ & 1.85 & 4.49 & 2.36 & 3.80 &  \\
\cline{2-8}
 & \multirow{4}{*}{Multimodal} & $\mathrm{PW}^{\mathrm{PD}}_{4}+\mathrm{IW}^{\mathrm{PD}}_{1,2}$ & 1.49 & 4.06 & 1.67 & 3.61 & \multirow{4}{0.18\textwidth}{A distal pose with dense strain coverage gives the lowest overall error.} \\
 &  & $\mathrm{PW}^{\mathrm{PD}}_{4}+\mathrm{IW}^{\mathrm{PD}}_{3,4}$ & 1.11 & 3.89 & 1.38 & 3.23 &  \\
 &  & $\mathrm{PW}^{\mathrm{PD}}_{4}+\mathrm{IW}^{\mathrm{PD}}_{1,2,3,4}$ & 1.20 & 4.12 & 1.39 & 3.57 &  \\
 &  & $\mathrm{PW}^{\mathrm{PD}}_{2,4}+\mathrm{IW}^{\mathrm{PD}}_{1,2,3,4}$ & 1.01 & 3.45 & 1.17 & 3.05 &  \\
\specialrule{1.2pt}{0pt}{0pt}
\end{tabular}
\end{table*}

\textbf{Proportional correction.} Adding P to the tip point-wrench observer lowers slow-motion error from $2.22\%$ to $1.48\%$ and fast-motion error from $2.84\%$ to $1.75\%$ (Table~\ref{tab:injection_combination_results}). For strain correction, the benefit depends on coverage. Single-interval errors change little, while full-coverage fast-motion error falls from $2.74\%$ to $2.36\%$.

\textbf{Placement and coverage.} Pose measurements constrain accumulated deformation, while strain measurements constrain local deformation. Moving a single PD pose measurement from $s=1/4$ to the tip lowers fast-motion error from $2.92\%$ to $1.75\%$. Adding midpoint and quarter-point poses lowers it further to $1.19\%$. Extending strain coverage from the proximal quarter to three quarters lowers error from $3.25\%$ to $2.35\%$, with little benefit from full coverage. These tests favor distal pose placement and broad strain coverage up to the evaluation cross-section.

\textbf{Combining pose and strain.} Adding strain measurements to the tip pose lowers fast-motion error from $1.75\%$ to $1.67\%$ with proximal-half coverage and $1.38\%$ with distal-half coverage. Midpoint and tip poses with full strain coverage give the lowest error, $1.17\%$, close to $1.19\%$ with three poses alone. These results favor well-placed pose measurements, with strain sensing providing complementary improvements.

\section{Discussion}
\label{sec:discussion}
The common observer construction allows sensing configurations to be compared within the same dynamic model. The results show that measurement type, location, and correction gains must be considered together. We assess their effects through two design objectives: convergence speed with an accurate model in simulation, and estimation accuracy with an approximate model in experiments. The resulting guidance on sensing and gain selection should be interpreted in terms of these objectives.

\textbf{Sensing selection.} Measurement placement affects both objectives. In the simulations, gain retuning largely preserves convergence speed for external corrections as measurements move away from their informative ends. However, the required gains increase and can cause numerical instability. For internal-wrench corrections, unfavorable placement slows convergence even after retuning. Under model uncertainty, the experiments show that distal pose measurements provide the main accuracy benefit. These measurements constrain accumulated deformation along the robot, while strain measurements constrain local deformation. The complementary improvements from strain sensing therefore depend on its spatial coverage. This distinction also affects how measurement corrections influence the reconstructed pose. Strain corrections act through spatial reconstruction and inherit its truncation error. Direct pose corrections are less sensitive to this error.

\textbf{Gain selection.} For a chosen sensing configuration, stiffness and inertia provide natural scales for the observer gains. The spring--mass analogy motivates parameterizing them through $\K$ and $\M$, leaving dimensionless factors to tune for each correction family and location. With this parameterization, the sweeps select the dimensionless gain factors. D-mode spatial sweeps compare the fastest convergence found at each location, while PD-mode sweeps identify the D gain that gives the fastest convergence for each fixed P gain. Once calibrated, the empirical relation between the optimal D gain and the P gain leaves only the P gain to tune. The choice of P gain balances model prediction against measurement information, a trade-off examined in the Monte Carlo study of \citep{zhengIJRR2026estimating}. The same $\K$- and $\M$-based parameterization also allows gains tuned in planar sweeps to be reused for three-dimensional motions because the gains found in this way are system characteristics. Off-axis planar sweeps gave optimal gains similar to those of the on-axis sweep. The tuning procedure also depends on the rod model. Both the steel rod and NiTi tube used here are effectively Kirchhoff, so angular and linear components need to be tuned separately. In the idealized balanced Cosserat rod simulated in \citep{zhengIJRR2026estimating}, $\K$ and $\M$ are each diagonal with identical entries. There, \eqref{eq:ref_gain_diagonal} approximates the optimal gains well without separate angular and linear scaling factors.

\textbf{Numerical sensitivity.} These sensing and tuning results were obtained with a shooting method. In this implementation, spatial integrator order, node count, time step, and shooting tolerances affect estimation accuracy, numerical stability, and runtime. However, the qualitative properties, including gain convexity, spatial dependence, and the P-gain trade-off, reflect the underlying system and are expected to be independent of the numerical method, provided the implementation is sufficiently resolved.

\textbf{Limitations and extensions.} The guidance above is subject to three main limitations. First, energy dissipation provides a design principle, but formal convergence results cover only boundary corrections. A general proof for interior and distributed corrections remains open. Second, the placement and gain-tuning guidance is based on numerical studies. In particular, the approximately linear relation between the optimal D gain and the P gain is empirical and lacks a theoretical justification. A systematic rule for selecting the P gain also remains open. Third, experimental validation is limited to one tendon-driven robot. Further tests are needed to establish how the findings transfer across robot designs. Other possible directions include load estimation, online parameter identification, and uncertainty quantification within the proposed framework.

\section{Conclusion}
\label{sec:conclusion}

This work presents a unified dynamic observer that accommodates heterogeneous sensing configurations through a common dissipative correction mechanism. The framework combines available measurements within the full Cosserat rod dynamics. It provides a common basis for investigating measurement placement and gain tuning, making their effects comparable within one estimator. These investigations show how sensing choices and correction gains jointly affect reconstruction performance. In the experiments, distal pose measurements provided the main accuracy benefit. Strain measurements offered complementary improvements that depended on their spatial coverage. The framework provides a systematic basis for adapting model-based dynamic state estimation to the sensing available on a continuum robot.

\appendix
\section{Notation and Modeling Details}
\label{sec:modeling_details}
\setcounter{equation}{0}
\renewcommand{\theequation}{\thesection\arabic{equation}}

\subsection{Notation in $SO(3)$ and $SE(3)$}
\label{sec:notation}

Denote by $SO(3)$ the special orthogonal group (the group of rotation matrices) and by $so(3)$ its associated Lie algebra.
Denote by $SE(3)=SO(3)\times\mathbb{R}^3$ the special Euclidean group (the group of homogeneous transformation matrices) and by $se(3)$ its associated Lie algebra.
A hat $\wedge$ in the superscript of a vector $\eta$ defines a matrix $\eta\cross$ whose definition depends on the dimension of $\eta$.
Specifically, if $\eta\in\mathbb{R}^3$, then $\eta\cross\in so(3)$ is such that $\eta\cross\xi=\eta\times\xi$ for any $\xi\in\mathbb{R}^3$ where $\times$ is the cross product.
In this case, $\eta\cross$ turns out to be a skew-symmetric matrix in $\mathbb{R}^{3\times3}$.
If $\eta=[w^\top,v^\top]^\top\in\mathbb{R}^6$ with $w,v\in\mathbb{R}^3$, then $\eta\cross\in se(3)$ is defined by
\begin{align*}
    \eta\cross=
    \begin{bmatrix}
        w\cross & v \\
        0_{1\times3} & 0
    \end{bmatrix}.
\end{align*}
The adjoint operator $\ad$ of $\eta=[w^\top~v^\top]^\top\in\mathbb{R}^6$ with $w,v\in\mathbb{R}^3$ is defined by
\begin{align*}
    \ad_\eta=
    \begin{bmatrix}
        w\cross & 0_{3\times3} \\
        v\cross & w\cross
    \end{bmatrix}.
\end{align*}
Let the superscript $\vee$ be the inverse operator of $\wedge$, i.e., $(\eta\cross)^\vee=\eta$.
The adjoint representation of any element $g=(R,p)\in SE(3)$ with $R\in SO(3)$ and $p\in\mathbb{R}^3$ is defined by
\begin{align*}
    \Ad_g=
    \begin{bmatrix}
        R & 0_{3\times3} \\
        p\cross R & R
    \end{bmatrix}\in\mathbb{R}^{6\times6}.
\end{align*}

\subsection{Kirchhoff Rod Component Equations}
\label{sec:kirchhoff_details}

The full Cosserat rod kinematics has six DOFs: two bending strains, one torsion strain, two shear strains, and one elongation strain. In some cases, the contributions of shear and elongation are comparatively small. Holding the linear strain at its reference value, $q\equiv q_o$, yields a Kirchhoff rod, whose three remaining internal DOFs are carried entirely by the angular strain $u$. The governing equations are:
\begin{align}
\dot{R} & = Rw\cross \label{eq:Rt} \\
\dot{p} & = Rv  \label{eq:pt}\\
R' & = Ru\cross \label{eq:Rs} \\
p' & = Rq \label{eq:ps} \\
\dot{u} & =w'+u\cross w \label{eq:ut} \\
\dot{q} & =v'+u\cross v-w\cross q \label{eq:qt} \\
\M_a \dot{w} & =m'+u\cross m+q\cross n \nonumber \\
& \quad - w\cross\M_a w - v\cross\M_l v+l \label{eq:wt} \\
\M_l \dot{v} & =n'+u\cross n- w\cross\M_lv +f \label{eq:vt}
\end{align}
Here $m=\K_a(u-u_o)+m_{\text{act}}+\D_a\dot{u}$, while $n$ no longer follows from a constitutive law and instead plays the role of the Lagrange multiplier that enforces $q\equiv q_o$ \citep{boyer2022extended}. As shown in \citep{zhengIJRR2026estimating}, in the Kirchhoff case, the linear motion is completely determined by the angular motion, that is $p$ and $v$ can be fully recovered from $R$ and $w$, and vice versa if the motion is also planar.

\subsection{Tendon Routing and Friction}
\label{sec:tendon_friction_details}

For tendons routed through disk guides, interactions may be modeled as concentrated contact forces~\citep{feliu2024dynamic} or, when disks are sufficiently dense, as distributed wrenches. These are equivalent whether represented internally in $\Lambda$~\citep{renda2020geometric} or externally in $\F$~\citep{till2019real,tummers2023cosserat} as they can be converted by $\F_{\text{act}}=\Lambda_{\text{act}}'+\ad_\xi^\top\Lambda_{\text{act}}$. Because the distributed model proved more stable in our shooting implementation, we use it as an internal wrench. This finding is specific to shooting methods and was not tested with other algorithms.

The distributed internal wrench is given by \eqref{eq:actuator_model}. To model frictional tension loss at discrete contact disks $s_j$, $j=1,\dots,N_d$, let $\tau_{i,0}(t)$ be the actuator-side tension before the first disk. The contact point in global coordinates is
\begin{align}
    x_{i,j}(t)=p(s_j,t)+R(s_j,t)d_i(s_j).
\end{align}
The incoming and outgoing secants are
\begin{align}
  c_{i,j}^- & = x_{i,j-1}(t)-x_{i,j}(t), \\
  c_{i,j}^+ & = x_{i,j+1}(t)-x_{i,j}(t).
\end{align}
In the disk-$j$ frame, their unit vectors are
\begin{align}
  \hat t_{i,j}^- & = R(s_j,t)^\top \frac{c_{i,j}^-}{\|c_{i,j}^-\|}, \\
  \hat t_{i,j}^+ & = R(s_j,t)^\top \frac{c_{i,j}^+}{\|c_{i,j}^+\|},
\end{align}
The wrap angle is therefore
\begin{align}
  \phi_{i,j} = \arccos\!\big(-(\hat t_{i,j}^-)^\top \hat t_{i,j}^+\big),
\end{align}
and the Capstan update is
\begin{align}
  \tau_{i,j+1} = \tau_{i,j} e^{-\mu \phi_{i,j}},
\end{align}
After multiple contacts,
\begin{align}
  \tau_{i,j} = \tau_{i,0} \exp\!\left(-\mu\sum_{r=1}^{j}\phi_{i,r}\right).
\end{align}
The resulting tension is piecewise constant in space:
\begin{align}
  \tau_i(s,t) = \tau_{i,j}(t)
  \quad \text{for } s\in[s_j,s_{j+1}).
\end{align}
Thus, tendon routing, the friction coefficient, and the measured actuator-side tensions $\tau_{i,0}(t)$ determine $\Lambda_{\text{act}}(s,t)$.

\section{Numerical Implementation Details}
\label{sec:implementation_details}
\setcounter{equation}{0}
\renewcommand{\theequation}{\thesection\arabic{equation}}
\setcounter{algocf}{0}
\renewcommand{\thealgocf}{\thesection\arabic{algocf}}

This appendix gives the discretization, constitutive derivation, and full algorithms underlying the shooting implementation in Section~\ref{sec:numerical_implementation}.

\subsection{Implicit Time-Stepping Scheme}

We denote a state variable $y(s,t)$ evaluated at discrete spatial and temporal nodes by $y[s,t]$. A generic implicit scheme writes its current time derivative as
\begin{align}
    \dot{y}[s,t]=c_0y[s,t]+y_h[s,t],
    \label{eq:generic_implicit_update}
\end{align}
where $c_0$ is scheme-dependent and $y_h$ contains terms known from previous time levels. For the strain and velocity,
\begin{align}
    \dot{\xi}[s,t] &=
    c_0\xi[s,t]+\xi_h[s,t], \notag\\
    \dot{\eta}[s,t] &=
    c_0\eta[s,t]+\eta_h[s,t].
    \label{eq:generic_implicit_xi_eta}
\end{align}
Thus, each outer-loop iteration reduces the time-discretized PDE to a spatial boundary-value problem with known $\xi_h$ and $\eta_h$. After accepting the solution, we update these history terms using the selected implicit scheme.

We next eliminate the strain algebraically at the current time step. Omitting $[s,t]$ for readability, we set $\Gamma_{\text{int},\text{P}}$ and $\Gamma_{\text{int},\text{D}}$ to zero wherever the corresponding correction is unused. Substituting \eqref{eq:generic_implicit_xi_eta} into \eqref{eq:internal_wrench_injection} gives
\begin{align}
    \check{\Lambda}
    ={}&
    \Gamma_{\text{int},\text{P}}(\xi-\bar{\xi})
    +\Gamma_{\text{int},\text{D}}
    (c_0\xi+\xi_h-\dot{\bar{\xi}}).
    \label{eq:implicit_internal_injection}
\end{align}
Substituting this result and $\dot{\xi}=c_0\xi+\xi_h$ into \eqref{eq:observer_constitutive_law} yields
\begin{align}
    \Lambda
    ={}&
    \K(\xi-\xi_o)
    +\D(c_0\xi+\xi_h)
    +\Lambda_{\mathrm{act}} \notag\\
    &+\Gamma_{\text{int},\text{P}}(\xi-\bar{\xi})
    +\Gamma_{\text{int},\text{D}}
    (c_0\xi+\xi_h-\dot{\bar{\xi}}).
    \label{eq:implicit_constitutive_substitution}
\end{align}
Solving for $\xi$ gives the inverse constitutive law:
\begin{align}
    \xi ={}&
    \big(
    \K+c_0\D+\Gamma_{\text{int},\text{P}}
    +c_0\Gamma_{\text{int},\text{D}}
    \big)^{-1} \notag\\
    &{}\times\Big[
    \Lambda-\Lambda_{\mathrm{act}}+\K\xi_o
    -(\D+\Gamma_{\text{int},\text{D}})\xi_h \notag\\
    &\hspace{12mm}
    +\Gamma_{\text{int},\text{P}}\bar{\xi}
    +\Gamma_{\text{int},\text{D}}\dot{\bar{\xi}}
    \Big].
    \label{eq:generic_inverse_constitutive_law}
\end{align}

The actuation wrench $\Lambda_{\mathrm{act}}$ depends on the current shape, which would require solving it together with the current state. We therefore compute it from the reference shape at the initial step and from the previous-step shape thereafter. This approximation is appropriate when consecutive shapes differ only modestly, as in real-time applications.

\begin{algorithm}[!htbp]
\SetAlgoLined
\LinesNumbered
\caption{Outer Implicit Time-Stepping Loop for the Cosserat Rod Observer}
\label{alg:boundary_observer}
\KwIn{Rod parameters $\M[s],\K[s],\D[s],\xi_o[s]$; discretization $\Delta s,\Delta t,N_s,N_t$ and implicit-integration coefficients; tendon tensions and external loads; measurements $\bar{g},\bar{\eta},\bar{\Lambda},\bar{\xi},\dot{\bar{\xi}}$ with their spatial--temporal indices; correction gains}
\KwOut{$\xi[s,t],\eta[s,t],\eta_{g}[s,t],g[s,t],\Lambda[s,t]$}

Initialize the reference configuration, the state arrays, and the time-integration history terms\;
Compute $\Lambda_{\mathrm{act}}[s,1]$ from the reference shape; solve the static shooting problem for the initial base wrench\;
\For{$t=2:N_t$}{
    Update $\Lambda_{\mathrm{act}}[s,t]$ from $g[s,t-1]$ and the current tendon tensions\;
    $(\xi,\eta,g,\Lambda)[\cdot,t]\leftarrow$ Algorithm~\ref{alg:shooting_step} with base-wrench guess $\Lambda[1,t-1]$\;
    Compute $\eta_{g}[s,t]$ from $g[s,t-1]$ and $g[s,t]$ by \eqref{eq:pose_reconstructed_velocity}\;
    Update the history terms $\xi_h[s,t+1]$ and $\eta_h[s,t+1]$ using the selected implicit scheme\;
}
\end{algorithm}

\subsection{Inner Shooting Solve}

These temporal and constitutive preparations reduce the observer PDE to the following spatial system:
\begin{align}
    \eta' &=
    \dot{\xi}-\ad_{\xi}\eta, \notag\\
    \Lambda' &=
    \M\dot{\eta}-\ad_{\eta}^{\top}\M\eta
    +\ad_{\xi}^{\top}\Lambda-\F, \notag\\
    g' &= g\xi^\wedge,
    \label{eq:shooting_spatial_system}
\end{align}
These equations are the spatial forms of the compatibility equation \eqref{eq:general_observer_1}, momentum balance \eqref{eq:general_observer_2}, and reconstruction equation \eqref{eq:construct_g_from_xi}. At each evaluation, we obtain $\xi$ from \eqref{eq:generic_inverse_constitutive_law}, the time derivatives from \eqref{eq:generic_implicit_xi_eta}, and $\F$ from \eqref{eq:observer_external_wrench}. We therefore march only $\eta$, $\Lambda$, and $g$ in arc-length. Point corrections are applied between continuous segments using \eqref{eq:observer_point_wrench_jump} and \eqref{eq:observer_point_velocity_jump}.

We then guess the unknown base wrench, integrate from base to tip using \eqref{eq:observer_base_pose_bc} and \eqref{eq:observer_base_velocity_bc}, and evaluate the residual in \eqref{eq:observer_tip_wrench_bc}. A nonlinear solver updates the guess until the residual converges. The resulting fields are returned to the outer loop, which advances the implicit-integration history. The structure is compatible with other time integrators, spatial integrators, and nonlinear solvers.

For the implementation evaluated here, we use BDF-$\alpha$ for time integration, a first-order exponential-map scheme for spatial integration, and a Levenberg--Marquardt method with Broyden Jacobian updates to determine the base wrench satisfying the tip boundary condition \eqref{eq:observer_tip_wrench_bc}.

\begin{algorithm}[!htbp]
\SetAlgoLined
\LinesNumbered
\caption{Inner Shooting Solve at a Fixed Time Step}
\label{alg:shooting_step}
\KwIn{Time-step index $t$; history terms $\xi_h[s,t],\eta_h[s,t]$; actuation wrench $\Lambda_{\mathrm{act}}[s,t]$; base-wrench guess $\Lambda[1,t]$; measurements available at time $t$ and their spatial indices; spatial integrator and nonlinear solver}
\KwOut{$\xi[s,t],\eta[s,t],g[s,t],\Lambda[s,t]$ at the current time step}

\While{the tip residual is not converged}{
    Set $\Lambda[1,t]$ to the current base-wrench guess, and $g[1,t],\eta[1,t]$ by \eqref{eq:observer_base_pose_bc}--\eqref{eq:observer_base_velocity_bc}\;
    If $\bar{\Lambda}_0[t]$ is available, add the base-velocity correction \eqref{eq:base_velocity_injection} to $\eta[1,t]$\;
    \For{$s=1:N_s-1$}{
        If $\bar{\xi}[s,t],\dot{\bar{\xi}}[s,t]$ are available, set $\Gamma_{\mathrm{int},\mathrm{P}}[s,t],\Gamma_{\mathrm{int},\mathrm{D}}[s,t]$ to their selected values; otherwise set them to zero\;
        Assemble $\F[s,t]$ by \eqref{eq:observer_external_wrench}\;
        If $\bar{g}[s,t],\bar{\eta}[s,t]$ are available, add the distributed external-wrench correction \eqref{eq:external_wrench_injection} to $\F[s,t]$\;
        Evaluate $\xi[s,t]$ by the inverse constitutive law \eqref{eq:generic_inverse_constitutive_law}, then $\dot{\xi}[s,t]$ and $\dot{\eta}[s,t]$ by \eqref{eq:generic_implicit_xi_eta}\;
        Evaluate $\eta'[s,t]$, $\Lambda'[s,t]$, and $g'[s,t]$ by \eqref{eq:shooting_spatial_system}\;
        If $\bar{\Lambda}[s,t]$ is available, compute the point-velocity correction $\check{\eta}[s,t]$ by \eqref{eq:velocity_injection}\;
        If $\bar{g}[s,t],\bar{\eta}[s,t]$ are available, compute the point-wrench correction $\check{\F}[s,t]$ by \eqref{eq:point_wrench_injection}\;
        Integrate $\eta,\Lambda,g$ one step in $s$ using the selected spatial integrator and apply the jump conditions \eqref{eq:observer_point_wrench_jump}--\eqref{eq:observer_point_velocity_jump}\;
    }
    If $\bar{g}_{\L}[t],\bar{\eta}_{\L}[t]$ are available, compute the tip-wrench correction $\check{\F}_{\L}[t]$ by \eqref{eq:tip_wrench_injection}\;
    Evaluate $\xi[N_s,t]$ by \eqref{eq:generic_inverse_constitutive_law} and form the tip residual from \eqref{eq:observer_tip_wrench_bc}\;
    Update the base-wrench guess using the selected nonlinear solver\;
}
\end{algorithm}

\bibliographystyle{SageH}
\bibliography{Ref_My_Publication,Ref_Soft_Robotics,Ref_Swarm_Systems}

\end{document}